\documentclass{article} 
\usepackage{iclr2027_conference,times}
\usepackage{enumitem}
\usepackage{amsthm}

\usepackage{amsmath,amsfonts,bm}

\def\eqref#1{equation~\ref{#1}}

\def\1{\bm{1}}

\DeclareMathAlphabet{\mathsfit}{\encodingdefault}{\sfdefault}{m}{sl}
\SetMathAlphabet{\mathsfit}{bold}{\encodingdefault}{\sfdefault}{bx}{n}

\usepackage{hyperref}
\usepackage{url}
\usepackage{booktabs}
\usepackage{graphicx}
\usepackage{subcaption}
\usepackage{pgfplots}
\usetikzlibrary{calc}
\usepackage[table]{xcolor}
\usepackage{multirow}
\usepackage{wrapfig}
\usepackage{makecell}
\usepackage[most]{tcolorbox}
\usepackage{tabularx}
\usepackage{bbm}

\title{BandRank: Interval-Anchored ListMLE for Threshold-Transferable Pointwise Reranking}

\author{
  \textbf{Yixin Qin}\textsuperscript{1}~
  \textbf{Shi-Zhe Chen}\textsuperscript{1,$\dagger$}\thanks{Project lead. \quad $^{\dagger}$Corresponding authors.}~
  \textbf{Zhiqi Yu}\textsuperscript{2}~
  \textbf{Siyuan Cheng}\textsuperscript{1}~
  \textbf{Jinwen Luo}\textsuperscript{3}~
  \textbf{Zheng Wei}\textsuperscript{1,$\dagger$} \\[0.6em]
  \textsuperscript{1}Tencent PCG \qquad
  \textsuperscript{2}The University of Hong Kong \qquad
  \textsuperscript{3}Tencent CSIG \\[0.4em]
  \texttt{\{wadeqin, shizhechen, hemingwei\}@tencent.com}
}

\iclrfinalcopy 
\begin{document}

\maketitle

\begin{abstract}
Pointwise neural rerankers are widely deployed for their $\mathcal{O}(N)$ inference efficiency, yet learning them effectively involves balancing within-query discrimination against cross-query score consistency. Hard pointwise targets discard distinctions between relevance grades, whereas listwise ranking objectives are shift-invariant and lack an absolute anchor, leading to cross-query scale drift that degrades global thresholding. 
We propose \textbf{BandRank}, an interval-anchored ListMLE training framework. BandRank couples ListMLE with a smooth two-sided softplus penalty defined over query-shared score bands, encouraging predictions to remain within grade-specific intervals while ListMLE governs the relative ordering.
To evaluate cross-query score reliability, we examine threshold transfer using transferred balanced accuracy (tr.\,BA) under frozen validation cuts. 
On the MultiVENT 2.0 video benchmark, BandRank improves on the previous state of the art by 7.6 points in nDCG@5 and 5.1 points in Recall@5, while improving lower-boundary tr.\,BA over a controlled pointwise BCE baseline by 2.1 points on verified judged negatives (70.4\% vs.\ 68.3\%) and by 6.1 points in full-pool candidate filtering under an unjudged-as-negative proxy (85.6\% vs.\ 79.5\%). 
Furthermore, BandRank transfers thresholds stably even under calibration-data scarcity, and the same objective and band layout carry over to visual document (MMDocIR) and text passage (TREC DL) reranking. Code is available at \url{https://github.com/qyx1121/BandRank}.
\end{abstract}

\section{Introduction}

Neural rerankers refine candidates returned by first-stage retrievers in two-stage retrieval systems~\citep{nogueira2019passage,karpukhin2020dense}. Pointwise rerankers score query--candidate pairs independently, enabling parallel $\mathcal{O}(N)$ inference without cross-candidate decoding~\citep{qwen3vlreranker,rank1}. Beyond sorting candidates within a query, their scores also support global thresholding for filtering irrelevant items, selecting retrieval cutoffs, and triggering downstream responses. These applications require a shared threshold to remain reliable across heterogeneous queries, making both \emph{within-query discrimination} and \emph{cross-query score consistency} essential.

Existing training objectives each satisfy only one of these requirements. Hard pointwise targets can compress graded relevance into rigid values and encourage score concentration~\citep{erank}, obscuring distinctions such as partial visual overlap versus exact semantic matches. Listwise objectives provide richer relative supervision, but objectives such as ListMLE~\citep{xia2008listwise} are invariant to additive score shifts and leave the score origin unidentified~\citep{yan2022}. Strong rankings can therefore coexist with query-dependent offsets that undermine global thresholding. Simply combining these objectives is not necessarily sufficient: point targets constrain score gaps as well as the score origin, potentially conflicting with the ranking loss. Prior work identifies incompatible optima for sigmoid and softmax cross-entropy under binary relevance~\citep{bai2023}. 

Our key insight is that absolute anchoring need not prescribe an exact score for every candidate. Instead, \emph{query-shared intervals} can establish grade-level score semantics while preserving flexibility for relative ordering. We instantiate this idea in \textbf{BandRank}, an interval-anchored ListMLE training framework. ListMLE learns fine-grained candidate orderings, while a smooth two-sided softplus penalty anchors predictions to predefined grade-specific score bands. The anchor has bounded logit-space gradients and approximately linear growth outside the bands; for the outermost grades, it imposes only a one-sided constraint. 

Training supervision combines coarse relevance tiers with fine-grained intra-tier orderings obtained through multi-run vision-language model (VLM) consensus. Both objectives train the same pointwise scorer, preserving standard $\mathcal{O}(N)$ inference. We evaluate score reliability through \emph{transferred balanced accuracy} (tr.\,BA): a threshold selected on validation queries is frozen and applied to held-out queries. We also test the case where only a few labeled dev queries are available for choosing the threshold.

Our main contributions are as follows:
\begin{enumerate}[leftmargin=*]
    \item \textbf{BandRank Framework:} 
    The anchor identifies the score origin that ListMLE leaves free, placing each relevance tier at a designed location on the absolute scale while preserving single-pass $\mathcal{O}(N)$ inference. In a controlled comparison with target locations matched, the interval anchor combines with ListMLE more favorably than a standard soft-target point anchor (65.3 vs.\ 63.2 nDCG@5; 70.4 vs.\ 68.9 judged tr.\,BA) and prior scale-calibrated listwise losses~\citep{yan2022,yu2025explain}; matched-curvature controls attribute the point-anchor gap to restoring strength rather than interval width (Appendix~\ref{app:mechanism_controls}).

    \item \textbf{Controllable Operating Regions:} 
    We show that interval anchors allow flexible intra-tier ranking while placing the operating threshold where the band layout predicts. By adjusting the predefined band layout, practitioners can directly steer the operating thresholds without sacrificing ranking fidelity, even under scarce-data calibration regimes.
    
    \item \textbf{Cross-Modal Empirical Validation:} 
    We evaluate across video (MultiVENT 2.0~\citep{multivent}), visual document (MMDocIR~\citep{mmdocir}), and text retrieval (TREC DL~\citep{trec19,trec20}). On MultiVENT~2.0, BandRank improves lower-boundary tr.\,BA over controlled BCE by $+2.1$ points on judged negatives ($70.4\%$ vs.\ $68.3\%$) and $+6.1$ points in full-pool unjudged filtering ($85.6\%$ vs.\ $79.5\%$), with consistent gains on densely judged TREC~DL and fully judged MMDocIR.

\end{enumerate}

\section{Related Work}

\subsection{Neural Reranking and Supervision Signals}
\label{sec:rw_paradigm}
Neural rerankers are commonly formulated as pointwise or listwise~\citep{nogueira2019passage}. Listwise rerankers~\citep{reasonrank, mmr5} model inter-candidate interactions but output permutations over a candidate window, carrying no magnitude comparable across queries. Pointwise rerankers~\citep{nogueira2019passage, qwen3vlreranker, rankvideo, rank1} score candidates independently with parallel $\mathcal{O}(N)$ inference, at the cost of list-level context.

Pointwise rerankers are traditionally trained with binary cross-entropy. Reasoning- and reinforcement-based rerankers~\citep{rank1, reasonrank, rankr1} improve discrimination on complex queries, but target orderings, selections, or binary judgments rather than a cross-query score scale. For graded relevance, prior work adopts generative integer targets~\citep{erank}, teacher-distilled soft ranking~\citep{ziprerank}, or softened pointwise targets with distillation and a pairwise term~\citep{rankvideo}. Most signals map each grade to a fixed scalar, turning ambiguity between adjacent grades into conflicting supervision and suppressing the intra-tier score variance essential for ranking.

\subsection{Calibration and Cross-Query Score Comparability}
\label{sec:rw_calibration}
Classical IR models per-query score distributions to derive probabilities and cutoffs~\citep{manmatha2001, arampatzis2011}, while generic monotonic calibrators~\citep{platt1999, guo2017} apply a single global mapping and cannot correct \emph{query-dependent} drift. In learning-to-rank, \citet{yan2022} show that listwise objectives are shift-invariant and restore an origin via multi-objective losses or a virtual reference candidate with a fixed score; \citet{bai2023} show that sigmoid and softmax cross-entropy have incompatible optima and propose ListCE for binary relevance. Industrial systems decouple the two objectives via dual logits~\citep{sheng2023} or gradient detachment~\citep{zhang2024}. GroupRank~\citep{grouprank} regularizes within-group score distributions, and \citet{ren2025self} calibrate list-view scores with point-view estimates; both remain tied to jointly scored candidates and thus fall outside our frozen-threshold pointwise protocol. Most closely related to our work, \citet{yu2025explain} study scale calibration for neural rankers with graded labels, and \citet{meng2026re} concurrently treat reranker scores as absolute judgments.

Our approach differs in two respects. First, prior anchors regress each score toward a point target, whereas we impose a soft interval per grade that is centered on the band with bounded, saturating gradients outside it, and one-sided for the outermost grades. Second, unlike the single reference candidate of \citet{yan2022}, our anchor applies a query-shared, grade-conditional penalty to every candidate, fixing where each tier lies on the absolute scale while ListMLE governs the ordering. We evaluate frozen-threshold transfer rather than distributional calibration.

\section{Method}

\subsection{Listwise Ranking Dataset Construction}
\label{sec:dataset_construct}

The training data is constructed upon the extended query set of MultiVENT 2.0~\citep{multivent,rankvideo}, which expands the original human annotations to a total of 9,267 training queries over 108,500 news videos across six languages.

\begin{figure}[htbp]
    \centering
    \includegraphics[width=0.85\textwidth]{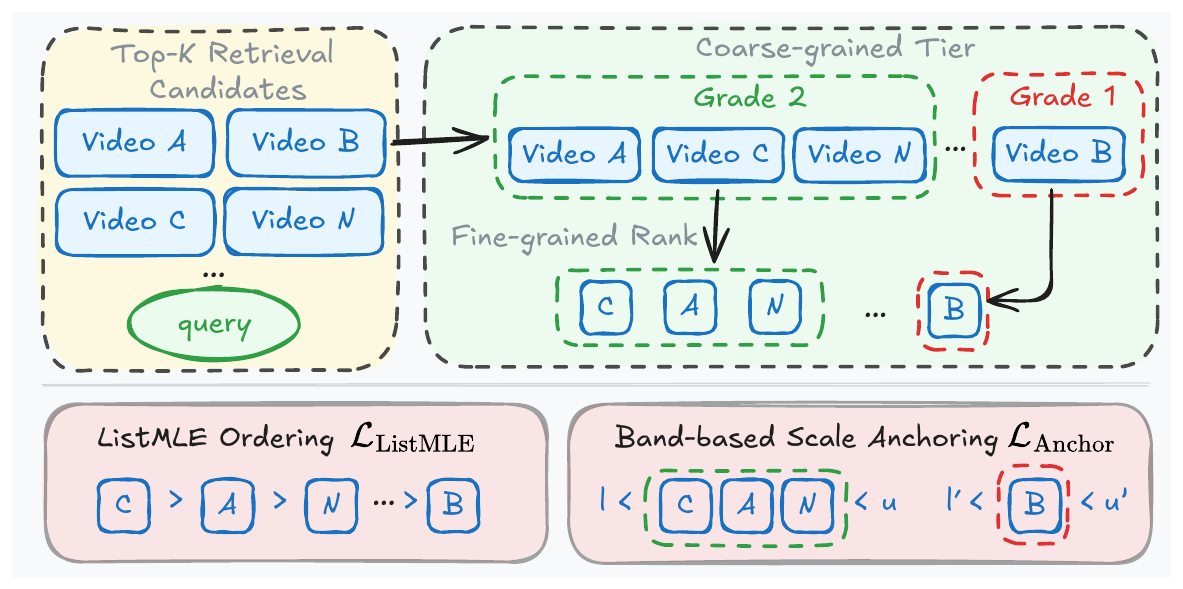} 
    \caption{Overview of the training pipeline. Top-$K$ candidates retrieved for each query are hierarchically organized via \textbf{(1) Coarse-grained Tiering} and \textbf{(2) Fine-grained Intra-tier Ranking}. The resulting golden permutation is supervised by $\mathcal{L}_{\textrm{ListMLE}}$ for relative intra-list ordering and regularized by $\mathcal{L}_{\textrm{Anchor}}$ into cross-query, grade-specific score bands.}
  \label{fig:framework}
\end{figure}

To mitigate the computational and cognitive burden of ranking the entire candidate pool simultaneously, we construct listwise training data via a two-stage pipeline (Figure~\ref{fig:framework}): coarse-grained tiering followed by fine-grained intra-tier ranking, both annotated by Qwen3.6-27B~\citep{qwen36}.

\paragraph{Coarse-grained Tiering.} 
We first employ an embedding model~\citep{omniembed} to retrieve the top 10 candidate videos for each query. Subsequently, Qwen3.6 evaluates the relevance of each query--candidate pair based exclusively on the sampled video frames. We restrict the annotator to frames so that training labels use only the evidence available to the reranker at inference. Following a predefined rubric, each candidate is assigned to one of four grades: \textbf{Grade 3} (\textit{Exact Match}), \textbf{Grade 2} (\textit{High Visual Deception}), \textbf{Grade 1} (\textit{Weakly Related}), and \textbf{Grade 0} (\textit{Irrelevant}).

\paragraph{Fine-grained Intra-tier Ranking.}
To break ties within grades 1--3, we conduct a second, listwise comparative ranking stage over candidate windows of at most five videos. To mitigate the inherent position bias of the VLM annotator, each window is evaluated under five input permutations (the identity order, its reversal, and three random shuffles). We then aggregate the resulting rankings by extracting their longest common subsequence (LCS) to form the final intra-tier rank. Grade~0 bypasses Stage~2 (and $55.3\%$ of per-query $G_{1..3}$ groups contain only one candidate, needing no tie-breaking); items omitted from the 5-run LCS keep their coarse grade and break intra-tier ties by retrieval score.

\paragraph{Dataset Statistics.} The pipeline yields 8{,}938 query candidate sets with a total of 98{,}339 query--video pairs. Each query is paired with 11 candidates on average, typically consisting of one ground-truth video and ten graded negative candidates. Across all evaluated pairs, the label distribution for Grades 0--3 is 45{,}610, 30{,}492, 13{,}277, and 8{,}960, respectively.
More details on the dataset construction are provided in Appendix~\ref{app:multivent_data}.

\subsection{Interval-Anchored ListMLE Training}
\label{sec:training}
The overall objective balances listwise relative ordering with cross-query absolute scale calibration:
\begin{equation}
\mathcal{L} = \lambda_{\text{ListMLE}}\,\mathcal{L}_{\text{ListMLE}}
          + \lambda_{\text{Anchor}}\,\mathcal{L}_{\text{Anchor}},
\label{eq:total-loss}
\end{equation}
where $\lambda_{\text{ListMLE}}$ and $\lambda_{\text{Anchor}}$ are balancing hyperparameters.

\paragraph{Listwise Ordering.}
For a given query paired with $n$ candidate videos, let $\pi = (\pi_1, \dots, \pi_n)$ denote the target permutation. This golden order is hierarchically determined: candidates are sorted by descending \emph{grade}, with ties broken by ascending \emph{intra-grade rank} (relaxing $\pi$ to a tie-aware partial order that leaves non-LCS or Grade~0 candidates tied yields similar results; Appendix~\ref{app:tie_aware}).

Let $z_i$ be the predicted raw logit for candidate $i$; the reported relevance score is $s_i = \sigma(z_i) \in [0, 1]$, obtained through the sigmoid function $\sigma(\cdot)$. Both loss terms act directly on the logits $z_i$.
To learn the target order of candidates, ListMLE minimizes the negative log-likelihood of the ideal permutation $\pi$ under the Plackett--Luce model:
\begin{equation}
\mathcal{L}_{\text{ListMLE}}
= -\frac{1}{n}\sum_{i=1}^{n} \Biggl( z_{\pi_i} - \log \sum_{k=i}^{n} \exp(z_{\pi_k}) \Biggr).
\label{eq:listmle}
\end{equation}
While Eq.~\ref{eq:listmle} effectively optimizes intra-list ranking, it is shift-invariant. This unconstrained degree of freedom leaves scores uncalibrated and incomparable across queries.

\paragraph{Band-based Scale Anchoring.}
To align scores globally, we assign each relevance grade $g \in \{0,1,2,3\}$ a score band $[b_g, b_{g+1}]$ with boundaries $(b_0,\dots,b_4)=(0,\,0.4,\,0.6,\,0.8,\,1)$ and penalize out-of-band predictions. The penalty is applied in logit space, $[\ell_g, u_g] = [\sigma^{-1}(b_g),\, \sigma^{-1}(b_{g+1})]$, which avoids the vanishing factor $\sigma'(z)$ in saturated regions and keeps the anchor's scale comparable to $\mathcal{L}_{\text{ListMLE}}$. For a batch of $N$ candidates with logits $z_j$:
\begin{equation}
\mathcal{L}_{\text{Anchor}}
= \frac{1}{N}\sum_{j=1}^{N} \frac{1}{\beta}\Bigl[
    \mathrm{softplus}\bigl(\beta\,(\ell_{g_j} - z_j)\bigr)
    + \mathrm{softplus}\bigl(\beta\,(z_j - u_{g_j})\bigr)
  \Bigr],
\label{eq:anchor}
\end{equation}
where $\beta > 0$ controls the sharpness of the band edges ($\beta=1$ by default).
Since $\sigma^{-1}(0) = -\infty$ and $\sigma^{-1}(1) = +\infty$, the outer bounds vanish for Grades~0 and~3, and the anchor reduces to a one-sided barrier that only pushes Grade~0 down and Grade~3 up, leaving their separation to $\mathcal{L}_{\text{ListMLE}}$. For Grades~1 and~2, the anchor gradient vanishes at the logit-space band midpoint and grows smoothly outside the band (see Appendix~\ref{app:gradient_analysis}), retaining a mild midpoint preference at $\beta{=}1$ that vanishes as $\beta{\to}\infty$. In all cases its magnitude is bounded by $1$, so each candidate, including a mislabeled one, contributes at most $\lambda_{\text{Anchor}}/N$ to the gradient. Because the boundaries are shared across queries, each grade is encouraged to occupy the same region of the score scale for every query.

\section{Experiments}
\subsection{Experimental Setup}
\label{sec:setup}

\paragraph{Benchmarks.} 
Primary evaluations are conducted on MultiVENT 2.0~\citep{multivent} (2{,}546 test queries, 109{,}800 videos), reranking the top-100 candidate pools retrieved by OmniEmbed~\citep{omniembed}. MultiVENT~2.0 pairs 4-level grades---needed by the four-band geometry---with large query scale for under-explored video reranking. To test generalization to other modalities and denser annotations, we further extend evaluations to visual document retrieval on MMDocIR~\citep{mmdocir} and text passage ranking on TREC DL19/20~\citep{trec19,trec20}; each additional modality is trained separately under the same objective and band layout, with training-data construction and test-set isolation described in Appendix~\ref{app:crossmodal_data} and benchmark-specific candidate pools and label conventions in Appendix~\ref{app:benchmark_protocols}.

\paragraph{Evaluation Metrics and Threshold Transfer Protocol.}
For conventional intra-query ranking, we report standard nDCG@$K$ and Recall@$K$. 
To quantify whether a single cutoff transfers across queries, we establish \textit{transferred balanced accuracy} (tr.\,BA) alongside threshold-free AUC. Specifically, to prevent calibration leakage, queries are randomly partitioned into dev/test splits ($30/70\%$) over 20 random seeds. On each dev split, an optimal decision boundary is calibrated via $\tau^* = \arg\max_\tau \frac{1}{2}(\mathrm{TPR}(\tau) + \mathrm{TNR}(\tau))$; this $\tau^*$ is subsequently frozen and evaluated on the corresponding test split, with the mean test BA reported. Appendix~\ref{app:evaluation_protocol} details the threshold search, query eligibility, and calibration protocols. 

Our calibration benchmark focuses on the lower \textbf{Grade 2 vs.\ Grade 0} boundary (partially relevant vs.\ irrelevant),\footnote{Grade 3 is well separated from irrelevant candidates (Appendix~\ref{app:threshold_details}), while Grade 1 is omitted from boundary tuning due to severe annotation scarcity (only 112 instances in top-100 pools) and high label ambiguity.} with negatives drawn from the OmniEmbed top-100 pools: \textit{Judged Negatives} ($n{=}974$ human-annotated Grade~0) and \textit{Unjudged Negatives} (Grade~0 plus all unlabeled top-100 candidates, $n{\approx}245$K), the latter reflecting the realistic deployment setting where a threshold filters the full, largely unlabeled top-100 pool (audited in Appendix~\ref{app:unjudged_audit}).

\paragraph{Implementation Details.} 
For multimodal benchmarks (MultiVENT 2.0 and MMDocIR), we use Qwen3-VL-8B-Instruct~\citep{qwen3vl}, and Qwen3-8B~\citep{qwen3} for TREC DL. Following the tiered data in Sec.~\ref{sec:dataset_construct}, each training ranking list comprises one golden candidate ($\text{Grade } 3$) and seven lower-tier candidates ($\text{Grades } 0\text{--}2$) sampled from the candidate pool. All models are fine-tuned using LoRA~\citep{lora} on attention and MLP projections. We fix the objective trade-off weights to $\lambda_{\text{ListMLE}} = \lambda_{\text{Anchor}} = 1.0$ and barrier steepness to $\beta = 1$ (sensitivity analysis in Appendix~\ref{app:hyper-sensitivity}), with band boundaries set to $(b_1, b_2, b_3) = (0.4, 0.6, 0.8)$. Full training configurations and scoring templates are detailed in Appendix~\ref{app:training_recipe}.

\subsection{Baselines}
\label{sec:baselines}
We evaluate two representative models on the same OmniEmbed top-100 candidates: 
Qwen3-VL-Reranker-8B~\citep{qwen3vlreranker}, serving as a strong zero-shot reference, and RankVideo-8B~\citep{rankvideo}, the previous supervised state-of-the-art on MultiVENT 2.0.

To eliminate discrepancies in candidate pool capacity and isolate the gain of our training objective, we construct a pointwise counterpart trained under identical settings to BandRank. It uses the exact same candidate pools, differing solely in optimizing the standard binary cross-entropy loss by binarizing all seven lower-tier candidates as negative ($0$). This model serves as the direct reference for our improvements in Table~\ref{tab:main} and the ablation in Sec.~\ref{sec:ablation}. The score extraction protocols and metric applicability for published baselines are detailed in Appendix~\ref{app:baseline_scores}.

\subsection{Main Results on MultiVENT~2.0}
\label{sec:results}

\subsubsection{Ranking Quality}
\label{sec:ranking}

As shown in Table~\ref{tab:ranking}, BandRank achieves new state-of-the-art ranking performance on MultiVENT 2.0, consistently outperforming all baselines across every evaluation cutoff.

\begin{table}[htbp]
\centering
\small
\setlength{\tabcolsep}{4.0pt}
\caption{Within-query ranking quality on MultiVENT 2.0. Best results are in \textbf{bold}.}
\label{tab:ranking}
\begin{tabular}{l lcccc c ccccc}
\toprule
& & \multicolumn{5}{c}{\textbf{nDCG@$K$ ($\uparrow$)}} & \multicolumn{5}{c}{\textbf{Recall@$K$ ($\uparrow$)}} \\
\cmidrule(lr){3-7} \cmidrule(lr){8-12}
& \textbf{Model} & 1 & 5 & 10 & 20 & 50 & 1 & 5 & 10 & 20 & 50 \\
\midrule
\textit{Dense} & OmniEmbed & 50.5 & 50.1 & 49.5 & 52.4 & 55.4 & 23.9 & 43.5 & 52.3 & 59.8 & 69.0 \\
\midrule
\textit{Reranker} & Qwen3-VL-Reranker-8B & 42.2 & 45.0 & 47.2 & 52.3 & 54.7 & 20.8 & 41.0 & 53.7 & 66.2 & 73.2 \\
& RankVideo-8B & 58.6 & 57.7 & 57.0 & 59.7 & 61.6 & 26.7 & 48.7 & 59.4 & 66.8 & 72.6 \\
& Pointwise BCE & 61.9 & 59.9 & 58.5 & 60.9 & 62.6 & 27.8 & 49.4 & 59.4 & 65.9 & 71.5 \\
\rowcolor{gray!12}
& \textbf{BandRank} & \textbf{66.4} & \textbf{65.3} & \textbf{63.6} & \textbf{65.7} & \textbf{66.8} & \textbf{30.7} & \textbf{53.8} & \textbf{64.3} & \textbf{70.3} & \textbf{73.9} \\
\bottomrule
\end{tabular}
\end{table}

Compared to the prior supervised SOTA RankVideo-8B, BandRank demonstrates decisive advantages, boosting top-tier precision by $+7.8$ nDCG@1 and Recall@10 by $+4.9$. More importantly, against the controlled Pointwise BCE baseline under identical candidate pools, our method delivers substantial margins across the board (e.g., $+4.5$ on nDCG@1 and $+5.4$ on nDCG@5). These gains substantiate that our joint listwise-anchor formulation fosters sharper discriminative capability at early ranks while maintaining robust coverage across deeper positions, remaining consistent across three seeds ($65.3{\pm}0.1$ nDCG@5 vs.\ $64.6{\pm}0.1$ for ListMLE-only and $60.1{\pm}0.1$ for BCE).

\subsubsection{Cross-Query Threshold Transfer}

\begin{table}[htbp]
\centering
\small
\setlength{\tabcolsep}{6.0pt}
\caption{
Cross-query threshold transfer and tier separability on MultiVENT~2.0. The lower boundary (Grade~2 vs.\ irrelevant) is evaluated using judged Grade~0 negatives and unjudged candidates treated as negatives. The upper boundary (Grade~3 vs.\ Grade~2) evaluates separation between two already-relevant tiers. $n$ counts negatives pooled over the top-100 candidates of all 2{,}546 queries. Metrics are in \%; best in \textbf{bold}.
}
\label{tab:main}
\begin{tabular}{l cc cc cc}
\toprule
& \multicolumn{4}{c}{\textbf{Lower: G2 vs.\ G0}} & \multicolumn{2}{c}{\multirow{2}{*}{\textbf{Upper: G3 vs.\ G2}}} \\
\cmidrule(lr){2-5}
& \multicolumn{2}{c}{(judged, $n = 974$)} & \multicolumn{2}{c}{(unjudged, $n \approx 245$K)} & \multicolumn{2}{c}{} \\
\cmidrule(lr){2-3} \cmidrule(lr){4-5} \cmidrule(lr){6-7}
\textbf{Model} & tr.\,BA & AUC & tr.\,BA & AUC & tr.\,BA & AUC \\
\midrule
Pointwise BCE & 68.3 & 74.0 & 79.5 & 85.2 & \textbf{67.5} & \textbf{73.2} \\
Qwen3-VL-Reranker-8B & \textbf{76.1} & \textbf{81.7} & 82.9 & 89.7 & 55.6 & 60.2 \\
RankVideo-8B  & 63.3 & 69.4 & 77.0 & 84.5 & 66.0 & 72.0 \\
\midrule
\rowcolor{gray!12}
\textbf{BandRank} & 70.4 & 77.5 & \textbf{85.6} & \textbf{92.3} & 66.8 & 72.0 \\
\bottomrule
\end{tabular}
\end{table}

Beyond within-query ordering, we evaluate the cross-query tier separability to examine score consistency across different queries (Table~\ref{tab:main}). We highlight three major findings:

\paragraph{Consistent gains across negative distributions.}
BandRank achieves the highest lower-boundary performance on the unjudged pool ($85.6\%$ tr.\,BA, $92.3\%$ AUC), outperforming pointwise BCE, Qwen3-VL-Reranker-8B, and RankVideo-8B by $6.1$, $2.7$, and $8.6$ tr.\,BA points. Its gain over BCE holds across all 20 query splits under both conventions ($+2.1$ judged, $+6.1$ unjudged).
These settings offer complementary views: judged negatives form a sparse human-verified subset (10.1\% of human labels), whereas the unjudged setting spans the full pool, treating unlabeled items as negatives. Model ranking reflects this difference: Qwen3-VL-Reranker-8B leads on judged data (76.1\% tr.\,BA), while BandRank leads on the unjudged pool. A human audit ($811$ pairs) finds $98.8\%$ true negatives among random unjudged items ($\le 6.3\%$ missed positives in top-2 predictions), with BandRank remaining ahead under false-negative corrections and top-$k$ exclusions (Appendix~\ref{app:unjudged_audit}). On the sparse judged-$G_0$ subset ($<0.4$ pairs/query), BandRank leads all unanchored and prior calibrated baselines trained on MultiVENT ($70.4\%$ vs.\ $65.8\%$--$69.9\%$; Tables~\ref{tab:ablation}--\ref{tab:calibration_controls}), though trailing zero-shot Qwen here remains a limitation; on benchmarks with denser confirmed negatives, BandRank surpasses the Qwen3 rerankers (Sec.~\ref{sec:generalization}).

\paragraph{Ranking quality does not guarantee threshold transfer.}
Within-query ranking metrics are invariant to query-specific monotone transformations of the scores and therefore cannot reveal whether a tier lands at the same absolute score across queries. Tables~\ref{tab:ranking} and~\ref{tab:main} exhibit this dissociation directly: although RankVideo-8B outperforms Qwen3-VL-Reranker-8B by $12.7$ nDCG@5 points ($57.7$ vs.\ $45.0$), it substantially trails it on lower-boundary transfer under both negative conventions ($63.3$ vs.\ $76.1$ judged, $77.0$ vs.\ $82.9$ unjudged tr.\,BA). Notably, despite its more modest nDCG@5 score ($45.0$), Qwen3-VL-Reranker-8B attains the highest judged-negative transfer across all compared models ($76.1$ tr.\,BA). Ranking-only evaluation therefore cannot certify that a reranker's scores support a shared cutoff across queries.

\paragraph{Boundary-specific performance.}
\label{sec:dissociation}

Lower-boundary gains do not fully transfer to the upper boundary:
BandRank achieves $85.6\%$ tr.\,BA on unjudged negatives, but its upper-boundary score is slightly below BCE ($66.8\%$ vs.\ $67.5\%$). This matches the band layout: Grades~0 and~2 are buffered by the Grade-1 interval $[0.4, 0.6]$, whereas Grades~2 and~3 share the boundary at $0.8$. Correspondingly, score-distribution diagnostics reveal greater lower-tier and smaller upper-tier separation than BCE (Appendix~\ref{app:tier_geometry}). Binary BCE ($G_3$ vs.\ $G_{0..2}$) devotes all supervision to this single cut, yet the $0.7$-point gap is not statistically significant. On the coarser Grade-3-vs-unjudged boundary,
BandRank still leads with $90.1\%$ tr.\,BA, compared to $88.3\%$ for BCE and $\le 87.8\%$ for external rerankers (Appendix~\ref{app:threshold_details}). Thus, the gap relative to BCE is confined solely to separating Grades~3 and~2.

\subsubsection{Ablation and Mechanism Analysis}
\label{sec:ablation}
We conduct ablation studies on MultiVENT~2.0 to dissect the individual contributions of our loss formulations and investigate the underlying calibration mechanisms.

\begin{table}[htbp]
\centering
\small
\setlength{\tabcolsep}{4.2pt}
\caption{Ablation of loss components on MultiVENT 2.0. Best results are in \textbf{bold}.}
\label{tab:ablation}
\begin{tabular}{c c c cc c cc}
\toprule
& & & \multicolumn{2}{c}{\textbf{Lower (tr.\,BA)}} & \multirow{2}{*}{\textbf{Upper (tr.\,BA)}} & \multicolumn{2}{c}{\textbf{Ranking}} \\
\cmidrule(lr){4-5} \cmidrule(lr){7-8}
\textbf{BCE} & \textbf{ListMLE} & \textbf{Anchor} & Judged & Unjudg. & & nDCG@5 & R@5 \\
\midrule
\checkmark & --         & --     & 68.3 & 79.5 & \textbf{67.5} & 59.9 & 49.4 \\
--         & \checkmark & --     & 69.9 & 84.4 & 66.1          & 64.5 & 53.0 \\
--         & --         & Band   & 69.3 & 84.0 & 67.0          & 64.0 & 53.1 \\
--         & --         & Point  & 68.9 & 83.1 & 66.0          & 63.9 & 52.8 \\
--         & \checkmark & Point  & 68.9 & 83.3 & 66.1          & 63.2 & 52.0 \\
\midrule
\rowcolor{gray!12}
--         & \checkmark & \textbf{Band} & \textbf{70.4} & \textbf{85.6} & 66.8 & \textbf{65.3} & \textbf{53.8} \\
\bottomrule
\end{tabular}
\end{table}

\begin{figure}[htbp]
    \centering
    \includegraphics[width=0.9\textwidth]{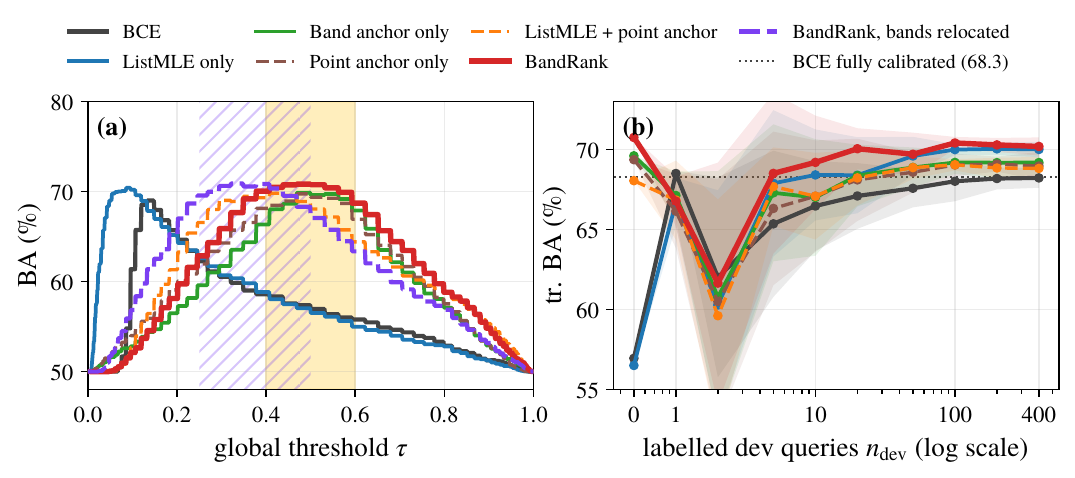}
        \caption{\textbf{(a)} BA vs.\ global $\tau$ on the lower boundary (G2 vs.\ judged G0; all queries, no tuning). Shaded: designed G1 band $[0.4, 0.6]$; purple dash-dotted: BandRank with bands at $(0.25, 0.5, 0.75)$ (hatched).
    \textbf{(b)} tr.\,BA with $\tau$ tuned on $n_{\mathrm{dev}}$ queries (20 splits; shaded: $\pm 1$ std); $n_{\mathrm{dev}}{=}0$: $\tau{=}0.5$; dotted: BCE with $30\%$ dev (reference).}
    \label{fig:op}
\end{figure}

\paragraph{Complementary Effects of the Objectives.}
As shown in Table~\ref{tab:ablation}, isolated ListMLE substantially boosts permutation quality over BCE ($64.5$ vs.\ $59.9$ nDCG@5), but its shift-invariance leaves the global score scale unconstrained. The band anchor alone exhibits the opposite profile: with no ranking objective at all, its transfer nearly matches ListMLE ($69.3$/$84.0$ vs.\ $69.9$/$84.4$ judged/unjudged tr.\,BA), i.e., it provides a usable global scale, although its ranking performance remains below the joint model ($64.0$ vs.\ $65.3$ nDCG@5). Combining the objectives yields the best ranking ($65.3$ nDCG@5) and transfer ($70.4$/$85.6$ judged/unjudged tr.\,BA), conceding only $0.2$ points to the band anchor alone on the upper boundary. Over ListMLE alone, the judged gain is modest ($+0.5$); the anchor mainly fixes \emph{where} the threshold lies ($\tau^*=0.516$, Table~\ref{tab:tau_star})---tuning $\tau^*$ on $30\%$ dev queries largely absorbs ListMLE's shift ($\tau^*{=}0.086$), whereas the gap widens under scarce calibration (Figure~\ref{fig:op}) and denser judgments (Appendix~\ref{app:crossmodal_controls}).

\paragraph{Band vs.\ Point Anchoring.}
To examine how the choice of anchoring loss affects joint optimization with ListMLE, rows 4–5 replace the band anchor with a point anchor
based on soft-target cross-entropy:
\begin{equation}
    \mathcal{L}_{\text{point}}
    = -\frac{1}{N}\sum_{j=1}^{N}
      \bigl[
        t_{g_j}\log\sigma(z_j)
        +(1-t_{g_j})\log(1-\sigma(z_j))
      \bigr].
    \label{eq:point-anchor}
\end{equation}
We set $(t_0,t_1,t_2,t_3)\approx(0,\,0.5,\,0.7101,\,1)$ to match the band anchor's minima for Grades~1--2 and limiting optima for Grades~0 and~3, while keeping candidate-level averaging and $\lambda_{\text{Anchor}}$ unchanged.

Adding the point anchor to ListMLE reduces nDCG@5 from $64.5$ to $63.2$ and judged tr.\,BA from $69.9$ to $68.9$, whereas the band anchor improves both to $65.3$ and $70.4$. The two anchors rank comparably alone ($63.9$ vs.\ $64.0$ nDCG@5); the gap arises only when combined with ListMLE, which lowers the point anchor by $0.7$ but raises the band anchor by $1.3$. At the tested weight, band anchoring is therefore more compatible with ListMLE, even when the point targets are aligned with the band anchor's optima. This comparison controls for target placement, but not gradient shape or effective regularization strength (Appendix~\ref{app:gradient_analysis}). Appendix~\ref{app:mechanism_controls} controls for both: the point anchor has ${\sim}2\times$ weaker midpoint curvature, and once matched it performs on par with BandRank ($65.2$ vs.\ $65.3$ nDCG@5), while a flat $\beta{\to}\infty$ hinge band retains transfer ($70.5$/$85.5$ tr.\,BA). The gap thus reflects restoring strength rather than interval width, which the smooth band supplies without per-grade reweighting.

\paragraph{Comparison with Prior Scale-Calibrated Ranking Losses.}
Table~\ref{tab:calibration_controls} compares BandRank with the three calibration paradigms of \citet{yan2022} and \citet{yu2025explain} under identical 4-level supervision (formulations in Appendix~\ref{app:prior_calibrated_losses}). A single virtual reference at logit $0$ between $G_1$ and $G_2$ (\emph{Ref.-Cand.\ ListMLE}) cannot anchor four tiers simultaneously ($\tau^*{=}0.211$), while scalar-target losses (\emph{Calibrated Softmax}, \emph{Softmax$+$MSE}, and \emph{ListMLE$+$Soft-BCE}) hurt ranking ($62.3$--$63.3$ nDCG@5), with Soft-BCE also restoring too weakly to prevent Grade-2 drift ($\tau^*{=}0.429$). Among these objectives, only BandRank improves both ranking and transfer over ListMLE-only.

\begin{table}[htbp]
\centering
\footnotesize
\vspace{-4pt}
\renewcommand{\arraystretch}{0.95}
\setlength{\tabcolsep}{3.0pt}
\caption{Comparison with prior scale-calibrated listwise losses~\citep{yan2022,yu2025explain} under matched 4-level supervision on MultiVENT~2.0 ($\tau^*$: dev-tuned threshold, ideally near $0.5$; $\text{BA@0.5}$: BA at fixed $\tau{=}0.5$ without tuning). Best in \textbf{bold}.}
\label{tab:calibration_controls}

\begin{tabular}{@{}l cc cc c c@{}}
\toprule
& \multicolumn{2}{c}{\textbf{nDCG}} & \multicolumn{2}{c}{\textbf{Lower tr.\,BA}} & & \textbf{BA@0.5} \\
\cmidrule(lr){2-3} \cmidrule(lr){4-5}
\textbf{Listwise Objective} & \textbf{@1} & \textbf{@5} & \textbf{Judg.} & \textbf{Unjudg.} & $\boldsymbol{\tau^*}$ & \textbf{(J / U)} \\
\midrule
ListMLE-only                              & 65.8 & 64.5 & 69.9 & 84.4 & 0.086 & 57.0 / 59.1 \\
\midrule
Calibrated Softmax~\citep{yan2022,yu2025explain} & 63.3 & 62.3 & 65.8 & 81.0 & 0.600 & 66.2 / 80.9 \\
Ref.-Cand.\ ListMLE~\citep{yan2022}       & 65.8 & 64.7 & 68.8 & 84.3 & 0.211 & 63.1 / 68.4 \\
Softmax $+$ MSE~\citep{yan2022}           & 63.4 & 63.3 & 69.1 & 83.2 & 0.531 & 69.2 / 82.5 \\
ListMLE $+$ Soft-BCE & 64.4 & 63.2 & 68.9 & 83.3 & 0.429 & 68.9 / 77.6 \\
\midrule
\rowcolor{gray!12}
\textbf{BandRank ($\beta{=}1$, Ours)}     & \textbf{66.4} & \textbf{65.3} & \textbf{70.4} & \textbf{85.6} & 0.516 & \textbf{70.8 / 83.2} \\
\bottomrule
\end{tabular}
\vspace{-4pt}
\end{table}

\paragraph{Threshold Robustness and Limited-Data Calibration.}
Figure~\ref{fig:op}a shows that anchoring moves the BA peak into the designed band: BandRank maintains $\geq 68.7\%$ BA over $[0.4, 0.6]$, whereas BCE and ListMLE alone peak near $\tau=0.1$ and fall to $57\%$ at $\tau=0.5$.
With only 10 queries (Figure~\ref{fig:op}b), BandRank achieves $69.2\%$ tr.\,BA, compared with $66.5\%$ for BCE at the same budget and $68.3\%$ for BCE using the full development split (30\% of queries).
Without threshold tuning, the default $\tau=0.5$ yields $70.8\%$ BA.
These results support the utility of the learned score scale under limited calibration data.

\paragraph{Controllable Operating Boundaries.}
Beyond robustness to threshold choice, we examine whether the location of the operating region can be adjusted through the band layout. Changing the predefined boundaries from $(0.4, 0.6, 0.8)$ to $(0.25, 0.5, 0.75)$ shifts the high-BA region toward lower thresholds (Figure~\ref{fig:op}a), while preserving ranking quality ($65.3$ nDCG@5 for both layouts). Although only two layouts were tested, this comparison suggests that the band layout provides a way to adjust the operating region without sacrificing ranking quality.
The dev-selected threshold confirms that the operating point is designed rather than discovered: BandRank selects $\tau^*=0.516$, within $0.016$ of the band midpoint, whereas BCE, ListMLE-only, and Qwen3-VL-Reranker-8B land at $0.137$, $0.086$, and $0.125$. What the anchor fixes is this \emph{location}---the across-split dispersion of $\tau^*$ is already small for every fine-tuned model and, once normalized by tier separation, does not favor our objective. At the individual query level, however, BandRank aligns per-query grade centers with the target bands and concentrates per-query optimal cutoffs near $0.5$, reducing the accuracy drop from per-query oracle thresholds to a single shared $\tau^*$ while leaving within-query separability unchanged (Appendix~\ref{app:mismatch_diagnostics}). The same frozen threshold also transfers to held-out languages, held-out query types, and a five-fold reduction in pool depth. Appendix~\ref{app:transfer_scope} reports these analyses; additional limited-data calibration results are in Appendix~\ref{app:threshold_details}.

\paragraph{Test-time query-wise normalization is complementary, not a replacement.}
A natural alternative to training-time anchoring is to remove each query's offset at inference using pool statistics, as in metasearch score normalization and ranked-list truncation~\citep{montague2001relevance,arampatzis2009stop}. On MultiVENT, mean centering helps both models: it raises BandRank from $70.4$ to $73.5$ and ListMLE-only from $69.9$ to $71.4$, so a normalized ListMLE baseline does exceed raw BandRank on this boundary, while the gap between the two widens from $0.5$ to $2.1$ once both are normalized. The mechanisms nonetheless differ. Applying a global $\tau$ after mean centering is equivalent to an \emph{adaptive} threshold $\tau + \mu_{\mathrm{pool}}$ on raw scores, so each decision depends on which other candidates were retrieved, and the approach does not apply when items must be judged individually. Its effect is also benchmark-dependent: $+4.7$ tr.\,BA on MMDocIR but $-12.4$ on TREC~DL, consistent with the far more variable per-query positive rate on TREC~DL (coefficient of variation $1.58$ vs.\ $0.61$). Query-wise normalization is therefore best treated as an optional, per-benchmark add-on to an anchored scale rather than a substitute for it (Appendix~\ref{app:normalization}).

\begin{table*}[htbp]
\centering
\caption{Cross-modal ranking performance. \textbf{(a)} MMDocIR top-20 reranking (macro-averaged over 10 domains). \textbf{(b)} TREC DL passage reranking on BM25 top-100 (nDCG@10). Qwen3-VL-Rer.-8B and Qwen3-Rer.-8B denote Qwen3-VL-Reranker-8B and Qwen3-Reranker-8B, respectively. Best results are in \textbf{bold}.} 
\label{tab:ranking_crossmodal}
\newcommand{\cg}{\cellcolor{gray!12}}
\newcommand{\cgL}[1]{\multicolumn{1}{@{}>{\columncolor{gray!12}[0pt][\tabcolsep]}l}{#1}}
\newcommand{\cgR}[1]{\multicolumn{1}{>{\columncolor{gray!12}[\tabcolsep][0pt]}c@{}}{#1}}
\begin{minipage}[t]{0.60\textwidth}
\centering\small
\setlength{\tabcolsep}{4pt}
\textbf{(a) Visual Document Retrieval (MMDocIR)}\\[3pt]
\begin{tabular}{@{}l cccccc@{}}
\toprule
 & \multicolumn{3}{c}{$\mathrm{DSE}_{\textit{wiki-ss}}$} & \multicolumn{3}{c}{ColQwen2} \\
\cmidrule(r){2-4}\cmidrule(l){5-7}
\textbf{Model} & R@1 & R@3 & R@5 & R@1 & R@3 & R@5 \\
\midrule
\multicolumn{7}{@{}l}{\textit{First stage}}\\
Dense retriever & 46.0 & 69.5 & 77.1 & 60.4 & 79.0 & 84.1 \\
\midrule
\multicolumn{7}{@{}l}{\textit{Listwise}}\\
UniME      & 51.2 & 70.9 & 78.0 & 59.3 & 79.8 & 84.7 \\
LamRA      & 63.4 & 77.6 & 82.7 & 65.4 & 82.0 & 86.7 \\
MM-R5      & 66.1 & 79.1 & 83.8 & 68.5 & 83.0 & 86.6 \\
ZipRerank  & 64.2 & 84.8 & 89.0 & 66.1 & 84.9 & 89.3 \\
\midrule
\multicolumn{7}{@{}l}{\textit{Pointwise}}\\
LamRA & 62.2 & 82.4 & 87.1 & 62.4 & 82.9 & 87.2 \\
Qwen3-VL-Rer.-8B & \textbf{69.4} & \textbf{86.1} & \textbf{89.5} & \textbf{70.2} & \textbf{86.9} & \textbf{90.4} \\
\cgL{\textbf{BandRank}} & \cg 66.1 & \cg 85.5 & \cg 89.2 & \cg 66.9 & \cg 86.0 & \cgR{89.6} \\
\bottomrule
\end{tabular}
\end{minipage}
\hfill
\begin{minipage}[t]{0.38\textwidth}
\centering\small
\setlength{\tabcolsep}{5pt}
\textbf{(b) Text Passage Ranking (TREC DL)}\\[3pt]
\begin{tabular}{@{}l ccc@{}}
\toprule
\textbf{Model} & DL19 & DL20 & Avg. \\
\midrule
\multicolumn{4}{@{}l}{\textit{First stage}}\\
BM25 & 50.6 & 48.0 & 49.3 \\
\midrule
\multicolumn{4}{@{}l}{\textit{Listwise}}\\
Rank-R1    & 72.2 & 67.7 & 70.0 \\
Rearank    & 74.8 & 70.1 & 72.5 \\
\midrule
\multicolumn{4}{@{}l}{\textit{Pointwise}}\\
JudgeRank  & 65.4 & 59.9 & 62.6 \\
Rank1      & 69.0 & 65.1 & 67.1 \\
Qwen3-Rer.-8B & 73.9 & 67.4 & 70.7 \\
ERank-32B & 70.8 & 65.5 & 68.1 \\
\cgL{\textbf{BandRank}} & \cg\textbf{74.9} & \cg\textbf{70.4} & \cgR{\textbf{72.6}} \\
\bottomrule
\end{tabular}
\end{minipage}
\end{table*}

\subsection{Generalization across Modalities}
\label{sec:generalization}

We evaluate BandRank on MMDocIR for visual document retrieval and TREC DL19/20 for passage ranking, keeping the training objective and band boundaries unchanged.
On MMDocIR, following ZipRerank~\citep{ziprerank}, we rerank the top-$20$ pages from two retrievers~\citep{dse,colqwen} and compare against visual rerankers including UniME~\citep{unime}, LamRA~\citep{lamra}, MM-R5~\citep{mmr5}, ZipRerank, and Qwen3-VL-Reranker-8B.
On TREC DL, we rerank BM25's top-$100$ passages and compare against open-source passage rerankers including Rank-R1-7B~\citep{rankr1}, Rearank-7B~\citep{rearank}, JudgeRank-8B~\citep{judgerank}, Rank1-7B~\citep{rank1}, ERank~\citep{erank}, and Qwen3-Reranker-8B~\citep{qwen3embed}.

\paragraph{Ranking Performance.}
On MMDocIR (Table~\ref{tab:ranking_crossmodal}a), BandRank outperforms all open listwise rerankers at R@3 and R@5 under both retrievers. With $\mathrm{DSE}_{\textit{wiki-ss}}$, it surpasses ZipRerank by $1.9$ R@1 and MM-R5 by $6.4$ R@3 / $5.4$ R@5 points. While the same-size Qwen3-VL-Reranker-8B has higher Recall (up to $+3.3$ R@1), BandRank yields higher tr.\,BA (Table~\ref{tab:transferba}). On TREC DL (Table~\ref{tab:ranking_crossmodal}b), BandRank averages $72.6$ nDCG@10, beating ERank-32B by $4.5$ and Qwen3-Reranker-8B by $1.9$ points, and slightly tops Rearank-7B without test-time reasoning.

\begin{wraptable}{r}{0.53\columnwidth}
\centering
\footnotesize 
\vspace{-10pt}
\setlength{\tabcolsep}{3pt} 
\newcommand{\cg}{\cellcolor{gray!12}}
\caption{tr.\,BA (\%) under the protocol of Sec.~\ref{sec:setup} (20 seeded $30\%/70\%$ splits; dev-frozen threshold). Best results in \textbf{bold}.}
\label{tab:transferba}
\begin{tabular}{l l cc}
\toprule
\textbf{Dataset} & \textbf{Model} & tr.\,BA & AUC \\
\midrule
\multirow{3}{*}{\shortstack[l]{MMDocIR\\($\mathrm{DSE}_{\textit{wiki-ss}}$)}} 
  & LamRA                 & 78.8 & 86.9 \\
  & Qwen3-VL-Rer.-8B  & 81.1 & \textbf{90.5} \\
  & \cg\textbf{BandRank}  & \cg\textbf{82.7} & \cg90.2 \\
\cmidrule{1-4}
\multirow{3}{*}{\shortstack[l]{MMDocIR\\(ColQwen2)}} 
  & LamRA                 & 78.6 & 86.8 \\
  & Qwen3-VL-Rer.-8B  & 81.4 & \textbf{90.7} \\
  & \cg\textbf{BandRank}  & \cg\textbf{83.2} & \cg\textbf{90.7} \\
\cmidrule{1-4}
\multirow{5}{*}{\shortstack[l]{TREC\\DL 19+20}} 
  & BM25                  & 58.3 & 64.4 \\
  & ERank-14B             & 84.5 & 91.2 \\
  & Rank1-7B              & 84.6 & 93.0 \\
  & Qwen3-Rer.-8B     & 87.0 & \textbf{94.0} \\
  & \cg\textbf{BandRank}  & \cg\textbf{87.4} & \cg93.4 \\
\bottomrule
\end{tabular}
\vspace{-10pt}
\end{wraptable}

\paragraph{Cross-Query Threshold Transfer.}
Table~\ref{tab:transferba} evaluates threshold transfer across modalities
using the protocol in Sec.~\ref{sec:setup} (comparing score-producing pointwise rerankers; score extraction details in Appendix~\ref{app:baseline_scores}).
On MMDocIR, golden pages are positives and all remaining in-document
candidates are negatives. On TREC DL, we evaluate Grade~2 vs.\
Grade~0, treating unjudged passages as negatives. BandRank achieves the highest tr.\,BA on all evaluated settings, even where AUC is tied or slightly lower (90.2 vs. 90.5 on MMDocIR-DSE; 93.4 vs. 94.0 on TREC DL). The two metrics therefore come apart: tr.\,BA asks whether one frozen cut transfers, whereas AUC averages over all thresholds. On MMDocIR, it improves tr.\,BA over {Qwen3-VL-Reranker-8B} by $1.6$--$1.8$ points, winning all $20$ query splits under both retrievers. On TREC DL, it exceeds Qwen3-Reranker-8B by $0.4$ points ($13/20$ splits) and ERank-14B by $2.9$ points; the advantage over ERank also persists when both models are scored only on candidates for which ERank emits a parseable generation. We also ablate the loss components on both benchmarks (Appendix~\ref{app:crossmodal_controls}, Table~\ref{tab:crossmodal_controls}), observing the same pattern as in Sec.~\ref{sec:ablation}: BandRank consistently outperforms Pointwise BCE, ListMLE-only, and ListMLE~$+$~Point in ranking and tr.\,BA, and likewise leads on judged-only TREC~DL negatives ($83.8\%$ vs.\ $78.5\%$--$82.5\%$, and $82.0\%$ for Qwen3-Reranker-8B). Together, these results demonstrate that BandRank maintains robust cross-query threshold transfer across video, visual document, and text retrieval using identical band boundaries, while retaining competitive ranking quality.

\section{Conclusion}
In this paper, we studied the tension between within-query discrimination and cross-query score consistency in pointwise rerankers, and proposed \textbf{BandRank}, which couples ListMLE with a query-shared, grade-conditional softplus interval anchor at unchanged $\mathcal{O}(N)$ inference cost. Because the bands are the same for every query, the anchor removes the per-query score offset that ListMLE alone cannot determine, while ListMLE still decides the order within each list.
On MultiVENT~2.0, BandRank sets a new state of the art in ranking quality, improves frozen-threshold transfer over a controlled BCE baseline on every query split, and selects its operating threshold where the band layout predicts, which makes an untuned default threshold usable and ten calibration queries sufficient. With the same objective and band layout, it achieves the highest tr.\,BA among evaluated pointwise rerankers on MMDocIR and TREC~DL, with ranking quality competitive on MMDocIR and state of the art among compared open rerankers on TREC~DL.

\subsection*{AI use statement}
In this work, we used generative AI tools to generate synthetic training supervision: a frozen Qwen3.6-27B annotator assigns coarse relevance tiers and intra-tier rankings (Sec.~\ref{sec:dataset_construct}, Appendix~\ref{app:dataset_construct}); these labels are used only for training, never for evaluation. We also used AI assistants to provide feedback on the manuscript, including checking the consistency of reported numbers and the scope of claims against our results. We have not used generative AI tools to develop the conceptual framework, formulate mathematical claims, or propose hypotheses. Additionally, we used generative AI tools to edit the paper for readability and to assist with figure rendering and code editing. All AI-assisted outputs were reviewed by the authors, who take full responsibility for the content of this work.

\subsection*{Ethics statement}



This work fine-tunes rerankers on public retrieval benchmarks (MultiVENT~2.0, MMDocIR, TREC~DL, and MS~MARCO training queries) and does not collect new human-subject data. Evaluation labels are the official human judgments released with each benchmark; the VLM annotator is used only to manufacture training supervision.
The MultiVENT annotator sees sampled video frames and no titles, transcripts, or other metadata, which limits exposure of personal text while also inducing a visual-only rubric shift relative to the human judgments. We release training and evaluation code at our GitHub repository given in the abstract; we do not redistribute the underlying video, document, or passage corpora, which remain available from their original providers under their existing licenses.

\subsection*{Reproducibility statement}



Our implementation, including training and evaluation scripts, is linked in the abstract. Sec.~\ref{sec:training} states the objective and the scoring parameterization; Appendix~\ref{app:dataset_construct} documents candidate construction, the two-stage annotation pipeline, and the per-modality training corpora; Appendix~\ref{app:implementation_details} records optimizer settings (Table~\ref{tab:hyperparams}), the scoring template, the threshold-transfer protocol, and the per-benchmark evaluation instantiation; Appendix~\ref{app:gradient_analysis} derives the joint gradients; and Appendix~\ref{app:additional_results} reports the sensitivity, geometry, and robustness checks referenced in the main text.


\bibliography{iclr2027_conference}
\bibliographystyle{iclr2027_conference}

\appendix
\clearpage

\newtcolorbox{promptbox}[2]{%
  enhanced, unbreakable,
  colback=#1!4, colframe=#1!50, coltitle=black,
  fonttitle=\footnotesize\bfseries, fontupper=\small,
  title={#2}, boxrule=0.4pt, arc=1.2mm,
  left=6pt, right=6pt, top=8pt, bottom=6pt,
  attach boxed title to top left={yshift=-2pt, xshift=8pt},
  boxed title style={colback=#1!16, colframe=#1!50, boxrule=0.4pt, arc=0.8mm}}
\newtcolorbox{jsonbox}{%
  colback=white, colframe=black!25, boxrule=0.3pt, arc=0.8mm,
  left=5pt, right=5pt, top=3pt, bottom=3pt,
  fontupper=\ttfamily\small, before skip=5pt, after skip=2pt}

\section{Analysis of the Training Objective}
\label{app:gradient_analysis}

ListMLE encourages relative ordering, while the interval anchor controls grade-dependent score location. We analyze both objectives with respect to raw logits $z_j$; reported scores are $s_j=\sigma(z_j)$. For a query with $n$ candidates indexed by target order, define the Plackett--Luce selection probabilities
\begin{equation}
    p_{ij}
    = \frac{\exp(z_j)}{\sum_{k=i}^{n}\exp(z_k)},
    \qquad i\le j.
\end{equation}

\paragraph{ListMLE: Relative Ordering.}
Differentiating Eq.~\ref{eq:listmle} gives
\begin{equation}
    \frac{\partial\mathcal{L}_{\mathrm{ListMLE}}}{\partial z_j}
    = \frac{1}{n}
      \left(\sum_{i=1}^{j}p_{ij}-1\right).
    \label{eq:grad-listmle}
\end{equation}
For $n>1$, gradient descent promotes the first-ranked candidate and suppresses the last-ranked candidate. Intermediate candidates balance suppression at earlier selection stages against promotion at their own stage. The gradient direction therefore depends on target position and competing logits, rather than grade alone.
Since $\sum_j \partial\mathcal{L}_{\mathrm{ListMLE}}/\partial z_j=0$,
ListMLE is invariant to a common logit shift and does not fix an absolute score origin.

\paragraph{Anchor: Grade-Dependent Score Location.}
Let $\ell_g=\operatorname{logit}(b_g)$ and $u_g=\operatorname{logit}(b_{g+1})$.
Writing the per-candidate anchor loss as $a_g(z)$, its derivative is
\begin{equation}
    a'_g(z)
    = \sigma\bigl(\beta(z-u_g)\bigr)
      - \sigma\bigl(\beta(\ell_g-z)\bigr).
    \label{eq:grad-anchor}
\end{equation}
For finite endpoints, this derivative is negative below $m_g=(\ell_g+u_g)/2$ and positive above it. The unique minimum is therefore at the logit-space midpoint $m_g$, corresponding to score $\sigma(m_g)$. The derivative is bounded in magnitude by one and saturates far outside the band.

At finite $\beta$, the anchor retains a midpoint preference even inside the interval; it is not a zero-penalty region. As $\beta\to\infty$, the loss approaches
\begin{equation}
    a_g(z)
    \longrightarrow
    \max(0,\ell_g-z)+\max(0,z-u_g),
\label{eq:hinge-band}
\end{equation}
which is flat inside the band and linear outside.

For the outer grades, the infinite-boundary term vanishes:
\begin{equation}
    a'_0(z)=\sigma\bigl(\beta(z-u_0)\bigr)>0,
    \qquad
    a'_3(z)=-\sigma\bigl(\beta(\ell_3-z)\bigr)<0
\end{equation}
for finite $z$.
Thus, Grade~0 is pushed downward and Grade~3 upward, with loss infima approached as scores tend to $0$ and $1$, respectively.
The inner bands provide two-sided location control, whereas the outer bands impose one-sided penalties. 
\paragraph{Joint Optimization.}
For a query-level objective with both terms averaged over its $n$ candidates, the combined gradient is
\begin{equation}
    \frac{\partial\mathcal{L}_q}{\partial z_j}
    = \frac{1}{n}\left[
        \lambda_{\mathrm{ListMLE}}
        \left(\sum_{i=1}^{j}p_{ij}-1\right)
        + \lambda_{\mathrm{Anchor}}\,a'_{g_j}(z_j)
      \right].
\end{equation}
The ListMLE term depends on relative position and competing logits; the anchor term depends on grade and absolute logit location. The terms reinforce each other when they favor the same adjustment and compete otherwise. Within-grade score variation therefore reflects a balance between ranking pressure and the anchor's location preference.

\paragraph{Band-Aligned Point Anchor: Gradient Comparison.}
For the point loss in Eq.~\ref{eq:point-anchor}, the intermediate-grade targets are constructed as $t_g=\sigma(m_g)$ for $g\in\{1,2\}$, where $m_g=(\ell_g+u_g)/2$. The outer-grade targets are $t_0=0$ and $t_3=1$. These endpoints are left unclipped, and cross-entropy is evaluated in logit space for numerical stability.

Writing the per-candidate point loss as $c_g(z)$, its derivative is
\begin{equation}
    c'_g(z)=\sigma(z)-t_g.
\end{equation}
For Grades~1--2, this derivative vanishes at $z=\operatorname{logit}(t_g)=m_g$,
matching the band anchor's minimum. For Grade~0, $c'_0(z)=\sigma(z)>0$;
for Grade~3, $c'_3(z)=\sigma(z)-1<0$. Both anchors therefore have the same one-sided directions and limiting optima for the outer grades. In particular, neither anchor pulls low-scoring Grade-0 candidates upward. However, at $z{=}m_g$ ($g\in\{1,2\}$), the point loss has ${\sim}2\times$ weaker restoring curvature $c''_g(m_g)=\sigma(m_g)\bigl(1-\sigma(m_g)\bigr)$ ($0.250, 0.206$) than the band anchor's $a''_g(m_g)=2\beta\,\sigma\bigl(\beta\tfrac{\ell_g-u_g}{2}\bigr)\bigl(1-\sigma\bigl(\beta\tfrac{\ell_g-u_g}{2}\bigr)\bigr)$ ($0.480, 0.471$ at $\beta{=}1$), motivating the curvature-matched point controls in Appendix~\ref{app:mechanism_controls}.

\section{Training Data and Annotation}
\label{app:dataset_construct}
\subsection{MultiVENT candidate construction and label processing}
\label{app:multivent_data}

\paragraph{Candidate pool construction.}
The starting point is the pointwise training data of
RankVideo~\citep{rankvideo} over the extended MultiVENT~2.0 training queries,
which provides for each query one or more golden positive videos and a set of
mined hard negatives. We keep the 8{,}938 queries that have at least one golden
positive, and supplement each query with additional negatives from the
OmniEmbed~\citep{omniembed} top-100 retrieval list in descending retrieval
score, skipping documents already present, until every query has ten negatives.
This yields 89{,}379 query--negative pairs sent to the annotator; the negatives
mix the pre-mined hard negatives with freshly retrieved candidates.

\paragraph{Coarse-grained tiering.}
Each of the 89{,}379 query--candidate pairs is graded by
Qwen3.6-27B~\citep{qwen36} in an independent pointwise call. The annotator sees only sampled video frames and assigns one of nine tiers (T0--T8) under the rubric in Figure~\ref{fig:prompt-coarse}, which map onto the four grades as follows:
grade~3 (\textit{Exact Match}) $=$ T0; grade~2 (\textit{High Visual Deception}, hard negatives) $=$ T1--T3; grade~1 (\textit{Weakly Related}, soft negatives) $=$ T4--T6; grade~0 (\textit{Irrelevant}) $=$ T7--T8. The nine-tier design forces the annotator to first localize \emph{why} a video is deceptive (same subjects but a different occurrence; same action but different subjects; same event but the target action missing) before committing to a grade, which we found to produce substantially more hard negatives (grade~2) than directly
asking for a four-way judgement. Golden positives are not re-annotated and are directly assigned grade~3. 

\paragraph{Fine-grained intra-tier ranking.}
Ties within each tier are broken by a second, listwise annotation stage
(Figure~\ref{fig:prompt-finegrain}). Three design choices are worth noting.
\emph{(i) Which tiers are ranked.} Only grades 1--3 enter this stage; grade~0 videos keep their retrieval order, since ordering among irrelevant items carries no training signal. \emph{(ii) Reclassification of annotator grade~3.} Both official test judgments and a 3-annotator training audit (Appendix~\ref{app:human_agreement}) confirm that negatives the annotator placed in grade~3 are overwhelmingly visually deceptive hard negatives rather than exact matches, so all such negatives are reclassified as grade~2. \emph{(iii) Windowing.} Within each (query, grade) group, candidates are sorted by retrieval rank, truncated to the top five, and ranked in windows of at most five videos labeled A--E.

To mitigate the position bias of the annotator, every window is ranked under five input permutations---the identity order, its reversal, and three random shuffles from a fixed seed. The five resulting rankings are then aggregated by extracting their longest common subsequence to form the definitive intra-tier rank, preserving the relative order consistently agreed upon across permutations. Failed runs are discarded before aggregation; 99.2\% of windows have all five runs valid, and the five permutations show moderate-to-high consistency with a mean pairwise Spearman correlation of $0.64$ (median $0.75$).

\paragraph{Rank-list assembly.}
The two stages are merged into one rank list per query: candidates are ordered
by descending grade, and within a grade by the fine-grained order where
available, falling back to retrieval rank otherwise (all of grade~0 and groups
with a single candidate). Because a few event queries carry many golden videos, the number of grade-3 positives per query is capped at three, keeping the fine-grained order.
The final dataset contains 8{,}938 rank lists and 98{,}339 query--video pairs
($11.0$ candidates per query on average, typically one golden video plus ten
graded negatives), with grade distribution 45{,}610 / 30{,}492 / 13{,}277 /
8{,}960 for grades 0--3. Run locally with Qwen3.6-27B on one $8{\times}\text{H20}$ (96\,GB) node ($0$ API cost; positives set to $G_3$, Stage~2 only on multi-item $G_{1..3}$ windows), Stage~1/2 require $89{,}379$/$49{,}130$ calls ($698\text{M}$/$23.2\text{M}$ in/out tokens, $28$\,h / $224$ GPU-h) on MultiVENT~2.0, $514{,}701$/$91{,}218$ ($790\text{M}$/$65.0\text{M}$, $24$\,h / $192$ GPU-h) on MMDocIR, and $380{,}143$/$126{,}000$ ($260\text{M}$/$52.0\text{M}$, $9$\,h / $72$ GPU-h) on TREC~DL.

\subsection{Validating Rank-List Construction and Within-Grade Tie-Breaking}
\label{app:tie_aware}

When assembling each training rank list in Appendix~\ref{app:multivent_data}, candidates omitted from the 5-run LCS and all Grade~0 items are ordered by first-stage retrieval rank to form a strict permutation $\pi$. To verify that these tie-breaking rules do not inject harmful ordering noise, we relax ListMLE (Eq.~\ref{eq:listmle}) to a tie-aware partial order ($\succ$):
\begin{equation}
\mathcal{L}_{\text{ListMLE}}^{\text{tie}}
= -\frac{1}{n} \sum_{i : S(i) \neq \emptyset}
  \log \frac{\exp(z_i)}{\exp(z_i) + \sum_{k \in S(i)} \exp(z_k)},
\qquad S(i) = \{k : i \succ k\},
\end{equation}
which contrasts each candidate $i$ only against strictly lower-ranked items $S(i)$, leaving tied candidates out of each other's denominator.

\begin{table}[htbp]
\centering
\footnotesize
\setlength{\tabcolsep}{2.8pt}
\caption{Validating rank-list construction stages via tie-aware ListMLE on MultiVENT~2.0 ($\mathcal{L}_{\text{Anchor}}$ fixed across all BandRank rows). Best per column in \textbf{bold}.}
\label{tab:tie_aware}

\begin{tabular}{@{}l ll cc cc c@{}}
\toprule
& \multicolumn{2}{c}{\textbf{Intra-Order}} & \multicolumn{2}{c}{\textbf{nDCG}} & \multicolumn{2}{c}{\textbf{Lower tr.\,BA}} & \textbf{BA@0.5} \\
\cmidrule(lr){2-3} \cmidrule(lr){4-5} \cmidrule(lr){6-7}
\textbf{Method} & \textbf{$G_{1..3}$} & \textbf{$G_0$} & \textbf{@1} & \textbf{@5} & \textbf{Judg.} & \textbf{Unjudg.} & \textbf{(J / U)} \\
\midrule
Pointwise BCE   & --- & --- & 61.9 & 59.9 & 68.3 & 79.5 & 57.4 / 59.4 \\
BandRank (\textit{Coarse Ties})       & Tied & Tied & 65.4 & 64.5 & 70.4 & 85.0 & 70.7 / 83.8 \\
BandRank (\textit{Unanimous LCS})     & LCS & Tied & 65.6 & 64.7 & 70.3 & 85.0 & 70.6 / \textbf{83.9} \\
BandRank (\textit{Tied-$G_0$})        & LCS$+$ret. & Tied & 66.1 & 64.9 & \textbf{70.7} & 85.1 & \textbf{70.8} / 83.7 \\
\rowcolor{gray!12}
\textbf{BandRank (\textit{Full}, Ours)} & LCS$+$ret. & Ret. & \textbf{66.4} & \textbf{65.3} & 70.4 & \textbf{85.6} & \textbf{70.8} / 83.2 \\
\bottomrule
\end{tabular}
\end{table} 

Table~\ref{tab:tie_aware} steps through each stage of our rank-list construction from coarsest to finest:
(i) \emph{Coarse Ties} uses Stage-1 grades only ($G_3 \succ G_2 \succ G_1 \succ G_0$), leaving all same-grade items tied;
(ii) \emph{Unanimous LCS} adds Stage-2 5-run LCS pairs within $G_{1..3}$;
(iii) \emph{Tied-$G_0$} adds retrieval-rank tie-breaking within $G_{1..3}$ while keeping all $G_0$ items tied; and
(iv) \emph{Full} (default) also orders $G_0$ items by retrieval rank.
Stage-1 grades alone (\emph{Coarse Ties}) already capture most of BandRank's gains over Pointwise BCE ($+4.6$ nDCG@5 and $+2.1$/$+5.5$ judged/unjudged tr.\,BA), while Stage-2 LCS and retrieval tie-breaking steadily lift nDCG@1/5 from $65.4$/$64.5$ to $66.4$/$65.3$ without hurting calibration (\emph{Tied-$G_0$} reaches $70.7$ judged tr.\,BA, showing that threshold transfer does not rely on $G_0$ fallback).

\subsection{Agreement with Human Annotations}
\label{app:human_agreement}

To check whether the two-stage annotation pipeline agrees with human judgments, we apply it to the official MultiVENT~2.0 test judgments (2{,}546 queries, 16{,}116 query--video pairs graded on the same $0$--$3$ scale), with the annotator blind to the human labels. These annotations are used only for this analysis and never for training or evaluating rerankers. As in Appendix~\ref{app:multivent_data}, Qwen3.6-27B first grades each pair independently, then breaks within-grade ties in windows of at most five videos, each ranked under five input permutations and aggregated by their longest common subsequence. Ordering by grade and then by intra-grade rank gives a machine ranking of each query's judged videos, which we compare with the ranking implied by the human grades.

We evaluate alignment using pairwise concordance, defined as the proportion of video pairs (within the same query and having different human grades) where the machine ranking agrees with human preference; ties in machine predictions receive a score of $\tfrac{1}{2}$ (chance level: $50\%$). 
On this metric, our full pipeline achieves an $80.1\%$ concordance. Across the 2{,}059 queries with at least two distinct human grades, it yields an average tie-corrected Kendall's $\tau_b$ of $0.55$ (median $0.63$). 

Moreover, among the $103$ non-positive test pairs predicted as $G_3$ by Qwen3.6-27B, $89.3\%$ ($92/103$) are official human Grade~2 ($2.9\%$ $G_1$, $7.8\%$ $G_0$), validating $G_3{\to}G_2$ demotion. In a blind 3-annotator audit on training data ($400$ stratified pairs across $100$ queries plus $300$ same-query pairs), non-tied pairwise agreement is $87.1\text{--}90.8\%$ inter-annotator and $78.4\text{--}82.5\%$ with the training grade order ($95.6\text{--}97.8\%$ golden $\succ G_0$, $89.4\%$ $G_3{\succ}G_2$, $76.8\%$ $G_1{\succ}G_0$), while $71.4\%$ ($65/91$) of non-golden VLM-$G_3$ items have majority human label Grade~2 ($53.8\%$ scene/action match vs.\ $11.5\%$ exact event on $182$ checklist ratings).

\begin{figure}[!htbp]
    \centering
    \includegraphics[width=0.9\textwidth]{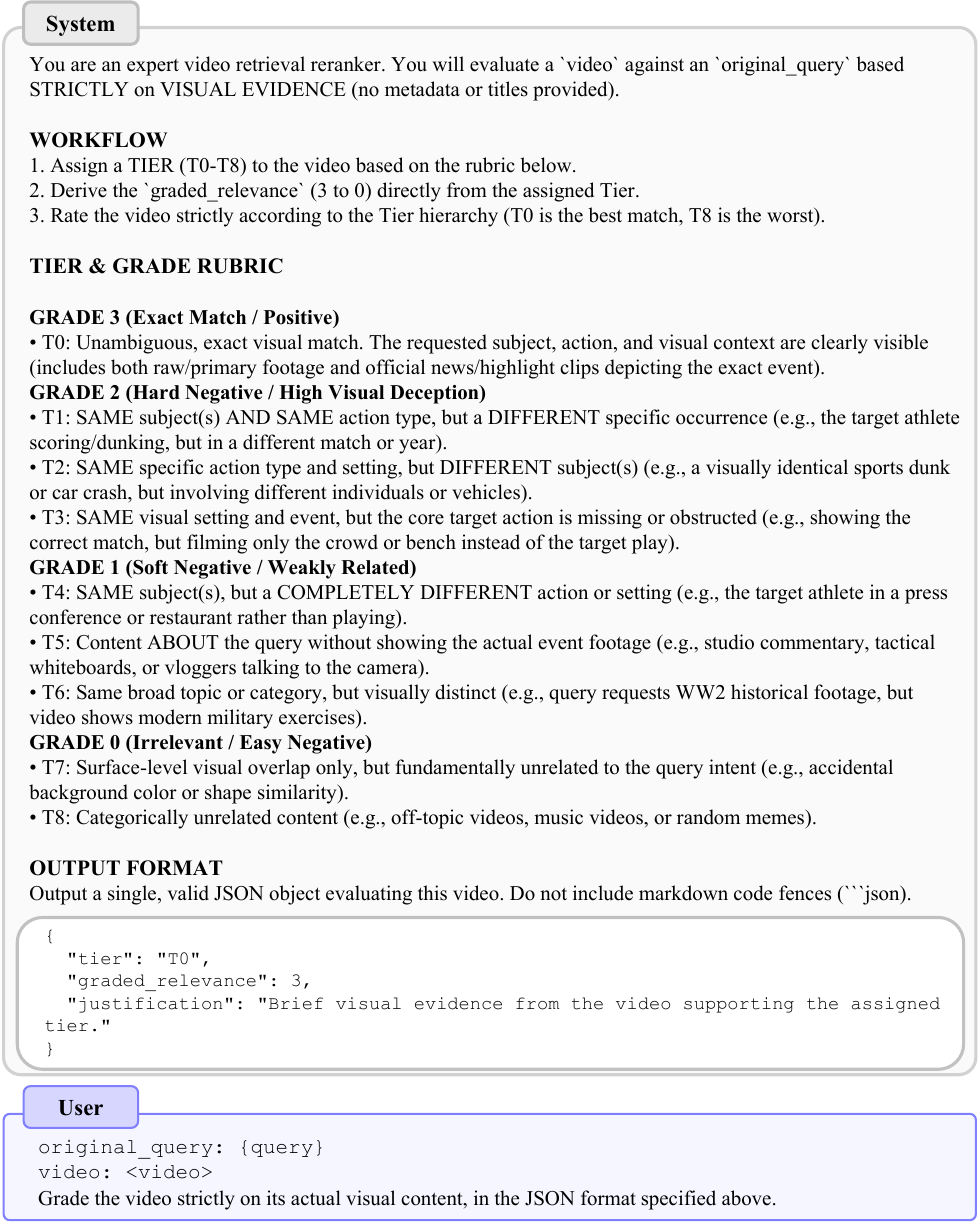}
    \caption{Annotator prompt for coarse-grained tiering.}
    \label{fig:prompt-coarse}
\end{figure}

\subsection{Training Data for MMDocIR and TREC~DL}
\label{app:crossmodal_data}

We instantiate the proposed two-stage annotation pipeline for TREC~DL and MMDocIR using benchmark-specific rubrics: the official four-level scale (perfectly / highly / related / irrelevant) for TREC~DL, and page-level answer relevance for MMDocIR. 
To prevent data contamination, all training queries are kept strictly disjoint from evaluation splits:
\begin{itemize}[leftmargin=*,noitemsep]
    \item \textbf{TREC~DL:} Queries are gathered from the MS~MARCO~v1 passage training split alongside the ReasonIR-HQ and Promptriever pools~\citep{erank}. Candidate passages retrieved via BM25 top-$k$ are labeled under the four-point rubric, where ground-truth (qrels) positives are assigned grade~3 and unverified grade-3 predictions are demoted to grade~2. This yields $517{,}939$ rank lists ($898{,}082$ pairs) disjoint from the DL19/20 topics, of which $20{,}088$ carry multi-passage pools ($\ge 2$ candidates; $400{,}231$ pairs) used in listwise training (singleton queries are dropped).
    \item \textbf{MMDocIR:} Using the official training split and the first-stage retriever, we construct $64{,}994$ rank lists ($580{,}020$ pairs) disjoint from the test queries. Golden pages from the official binary annotations are pegged at grade~3, and annotator grade-3 predictions on non-golden pages are demoted to grade~2, exactly as for TREC~DL.
\end{itemize}
In both benchmarks the annotator thus emits multi-level graded labels, and the training supervision is four-level on \emph{both} benchmarks; MMDocIR's binary official labels are used directly only at evaluation time (Appendix~\ref{app:benchmark_protocols}).

\begin{figure}[!h]
    \centering
    \includegraphics[width=0.9\textwidth]{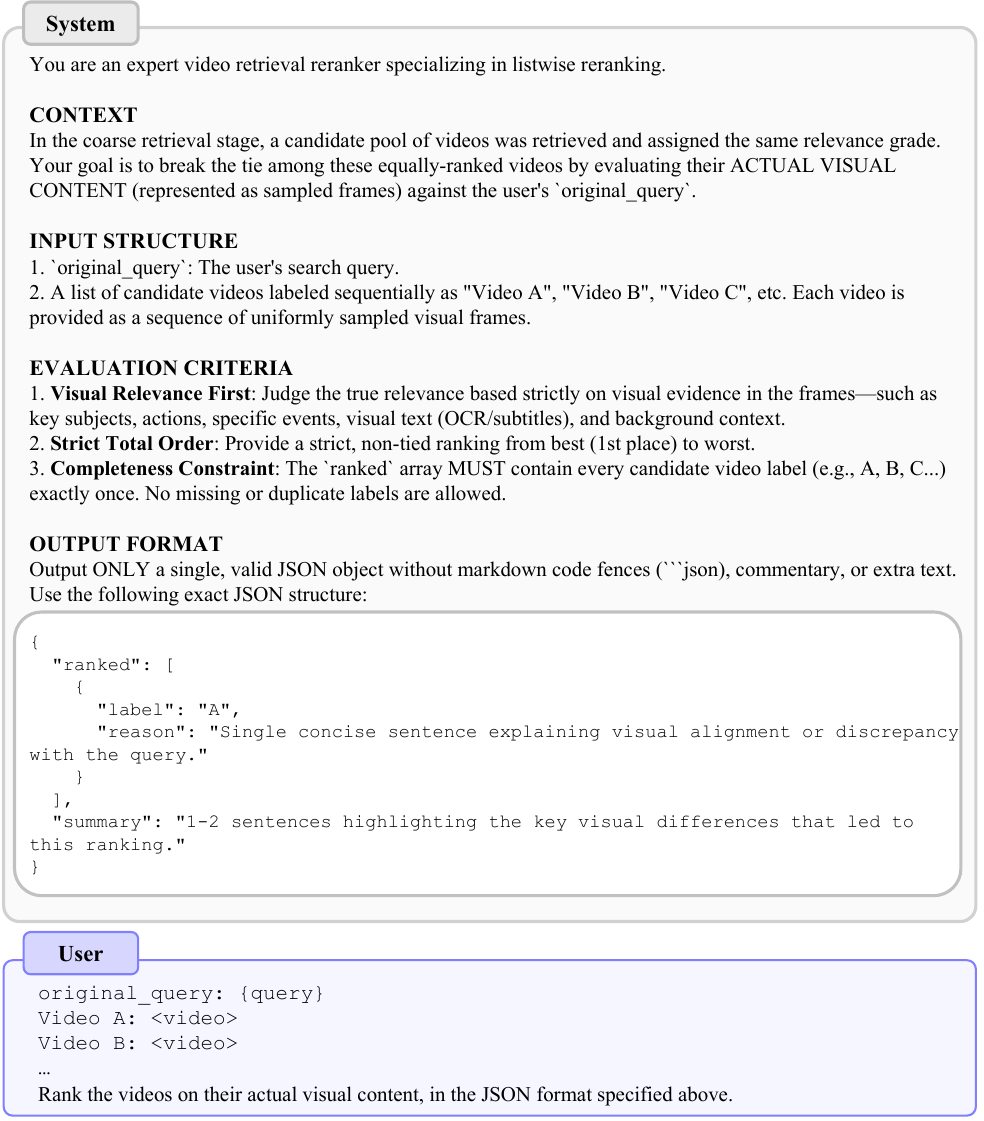}
    \caption{Annotator prompt for fine-grained intra-tier ranking.}
    \label{fig:prompt-finegrain}
\end{figure}

\subsection{Annotation Prompts}
\label{app:prompts}

In this section, we present the prompt templates employed in our two-stage data generation pipeline (Sec.~\ref{sec:dataset_construct}). 
Figure~\ref{fig:prompt-coarse} specifies the coarse-grained tiering prompt, where an annotator VLM assigns candidates to structured relevance tiers ($\mathrm{T0}$--$\mathrm{T8}$) mapped onto a four-point scale. 
To resolve intra-tier ties, Figure~\ref{fig:prompt-finegrain} illustrates the listwise prompt that determines a strict total ordering based on comparative visual evidence.

\section{Experimental and Evaluation Details}
\label{app:implementation_details}
This section details the model scoring mechanism and the shared training configuration for the main experiments. 

\subsection{Scoring Parameterization and Training Recipes}
\label{app:training_recipe}

\begin{figure}[htbp]
    \centering
    \includegraphics[width=0.9\textwidth]{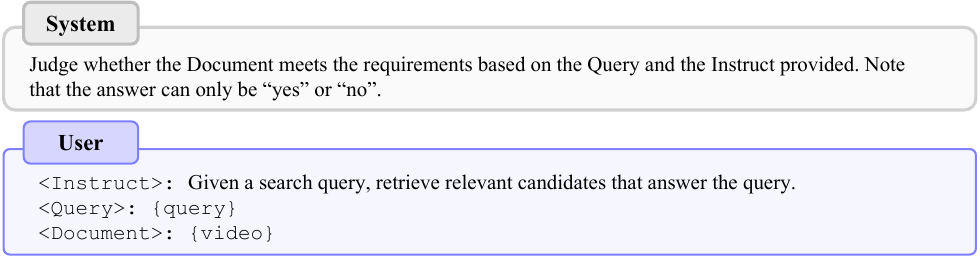}
    \caption{Pointwise scoring template of the reranker, shared by training and evaluation.}
\label{fig:prompt-reranker}
\end{figure}

Following the single-token formulation in Qwen3-VL-Reranker, our model adopts a \emph{pointwise scoring} scheme. Specifically, the relevance score for a query-candidate pair $(q, d)$ is computed from the logit difference between the \texttt{yes} and \texttt{no} tokens at the final generation step, squashed into $[0, 1]$ via a sigmoid function:
\begin{equation}
    s(q,d) = \sigma\big(\mathrm{logit}(\texttt{yes}) - \mathrm{logit}(\texttt{no})\big).
\end{equation}
The exact scoring prompt template is illustrated in Figure~\ref{fig:prompt-reranker}. Under this formulation, listwise supervision is imposed solely through the training loss without altering the underlying generative architecture.

For model training, all compared variants follow a unified recipe unless specified otherwise. We optimize the network using AdamW, applying LoRA adaptation to the language tower while keeping the vision encoder frozen. Detailed training hyperparameters and H20 runtime costs are summarized in Table~\ref{tab:hyperparams}.

\subsection{Baseline scores and metric applicability}
\label{app:baseline_scores}

This section describes score extraction and metric reporting for the
baselines evaluated in Sec.~\ref{sec:generalization}. For ZipRerank~\citep{ziprerank}, MM-R5~\citep{mmr5}, and UniME~\citep{unime}, we use their window-relative ranking outputs. 
These outputs encode relative position within a candidate list rather than a standalone relevance score. We therefore report ranking metrics for these models and omit them from the tr.\,BA comparison in Table~\ref{tab:transferba}.

For the pointwise baselines, Qwen3-VL-Reranker-8B~\citep{qwen3vlreranker} and Qwen3-Reranker-8B~\citep{qwen3embed} use
$s=\sigma(\ell_{\mathrm{yes}}-\ell_{\mathrm{no}})$, where $\ell$ denotes a token logit; Rank1-7B~\citep{rank1} similarly uses $s=\sigma(\ell_{\mathrm{true}}-\ell_{\mathrm{false}})$, and LamRA in pointwise mode uses the binary softmax $s=\sigma(\ell_{\mathrm{Yes}}-\ell_{\mathrm{No}})$ at the first generated
token. For these probability-scale outputs, we report tr.\,BA and AUC.
ERank-14B~\citep{erank} instead returns a confidence-weighted
predicted grade, $s_i=\mathrm{grade}_i\cdot\Pr[\mathrm{token}=\mathrm{grade}_i]$.
We evaluate this score with threshold-based metrics.

\subsection{Prior Scale-Calibrated Ranking Baselines}
\label{app:prior_calibrated_losses}
For the controlled comparison against existing training-time calibration methods in Sec.~\ref{sec:ablation} (Table~\ref{tab:calibration_controls}), we train three single-pass $\mathcal{O}(N)$ listwise objectives~\citep{yan2022,yu2025explain} under the same backbone, 4-level candidate lists, and optimization recipe as BandRank:
\begin{itemize}[leftmargin=*,noitemsep,topsep=2pt]
    \item \textbf{Calibrated Softmax:} $-\frac{1}{n}\bigl[\sum_i y_i z_i - (y_0 + \sum_i y_i)\log(1 + \sum_j e^{z_j})\bigr]$, which adds a fixed unit term to the softmax denominator to break shift-invariance, using exponential gains $y_g = (2^g - 1)/7$ and $y_0 = 1/7$ (chosen over linear gains, which yield $60.8$ nDCG@5).
    \item \textbf{Ref.-Cand.\ ListMLE:} inserting a virtual reference candidate with fixed logit $z_{\mathrm{ref}} = 0$ (score $0.5$) between $G_1$ and $G_2$ (grade $1.5$) into ListMLE (Eq.~\ref{eq:listmle}).
    \item \textbf{Softmax~$+$~MSE:} $-\frac{1}{n}\sum_i t_{g_i}\log\frac{e^{z_i}}{\sum_j e^{z_j}} + \frac{5}{N}\sum_j(\sigma(z_j) - t_{g_j})^2$, combining listwise softmax with scalar score regression toward $t_g$ (chosen over Softmax~$+$~LogLoss, which yields $62.8$ nDCG@5).
\end{itemize}

\begin{table}[htbp]
\centering
\footnotesize 
\renewcommand{\arraystretch}{0.98} 
\setlength{\tabcolsep}{4pt} 
\caption{Training configurations and hyperparameters for all variants.}
\label{tab:hyperparams}
\begin{tabular}{@{}ll@{}}
\toprule
\textbf{Configuration / Parameter} & \textbf{Value / Specification} \\
\midrule
\multicolumn{2}{@{}l}{\textit{\textbf{Model Architecture \& Scoring}}} \\
Backbone & Qwen3-VL-8B-Instruct \\
LoRA Settings & $r=16$, $\alpha=32$, dropout $0.05$, bias: none \\
LoRA Target Modules & Language tower (\texttt{q, k, v, o, gate, up, down\_proj}) \\
Frozen Components & Vision tower, all non-LoRA parameters \\
Scoring Formulation & $z = \mathrm{logit}(\texttt{yes}) - \mathrm{logit}(\texttt{no})$, $s = \sigma(z)$ \\
\midrule
\multicolumn{2}{@{}l}{\textit{\textbf{Loss Objective}}} \\
Total Objective & $\mathcal{L} = \lambda_{\text{ListMLE}}\mathcal{L}_{\text{ListMLE}} + \lambda_{\text{Anchor}}\mathcal{L}_{\text{Anchor}}$ \\
Hyperparameters & $\lambda_{\text{ListMLE}} = 1.0$, $\lambda_{\text{Anchor}} = 1.0$ \\
Anchor Bands (Grades 0--3) & $[0, 0.4]$, $[0.4, 0.6]$, $[0.6, 0.8]$, $[0.8, 1.0]$ \\
\midrule
\multicolumn{2}{@{}l}{\textit{\textbf{Training \& Optimization}}} \\
Optimizer & AdamW (weight decay $= 0$, grad clip $= 1.0$) \\
Learning Rate & $10^{-5}$ (cosine decay, warmup ratio $0.03$) \\
Batch Layout & 8 docs/query, 1 query/device, 4 grad accum steps \\
Total Effective Batch & 256 rows ($8 \times 4 \times 8$ GPUs; 32 query groups) \\
Training Epochs & 2 \\
Precision \& Framework & \texttt{bf16}, gradient checkpointing \\
Video Input & 32 frames per video, sampled at 2 fps \\
\midrule
\multicolumn{2}{@{}l}{\textit{\textbf{Compute \& Runtime (2 Epochs)}}} \\
GPU Setup & $1\times$ node with $8\times\text{NVIDIA H20}$ (96\,GB) GPUs \\
MultiVENT~2.0 ($560$ steps) & $12.7$\,h wall-clock ($101.6$ GPU-hours) \\
MMDocIR ($4{,}062$ steps) & $20.8$\,h wall-clock ($166.4$ GPU-hours) \\
TREC~DL ($1{,}256$ steps) & $4.9$\,h wall-clock ($39.2$ GPU-hours) \\
\bottomrule
\end{tabular}
\end{table}

\subsection{Threshold-transfer evaluation protocol}
\label{app:evaluation_protocol}

We select a separate threshold $\tau^*$ for each model by maximizing BA over all pooled dev query--candidate pairs, then apply it to the pooled test pairs using $\hat{y}=\mathbbm{1}[s>\tau^*]$. Thus, evaluation is at the pooled-pair level rather than macro-averaged across queries. Threshold search exhaustively evaluates the $m+1$ partitions induced by the $m$ distinct dev scores, including the all-positive and all-negative predictions. Ties are resolved in favor of the largest
searched threshold.

Dev and test queries are disjoint. Each eligible query contains candidates from both evaluated classes; we retain the intersection across models. We use $30\%$ dev and $70\%$ test splits over 20 random seeds ($0$--$19$) and report the mean. Where a paired comparison is discussed in the text, we also report the win count on identical splits.

Figure~\ref{fig:op}b varies the calibration budget over $n_{\mathrm{dev}}\in\{1,2,5,10,20,50,100,200,400\}$ queries, using the rest for testing. At $n_{\mathrm{dev}}=0$, we use $\tau=0.5$ without calibration. We also report two test-optimized references: the pooled oracle optimizes one threshold over pooled evaluation pairs, while the per-query oracle optimizes a threshold per query and macro-averages BA (Table~\ref{tab:norm}). Neither is used for threshold-transfer evaluation.

\subsection{Benchmark-Specific Evaluation Settings}
\label{app:benchmark_protocols}

\paragraph{MultiVENT 2.0 (Main Benchmark).}
MultiVENT 2.0~\citep{multivent} is a large-scale, multilingual benchmark designed for event-centric video retrieval across diverse real-world news and user-generated footage. Its test split comprises 2{,}546 queries evaluated against a 109{,}800-video corpus. We evaluate on the OmniEmbed top-100 candidate pool (254{,}600 pairs; first-stage Recall@100 = 74.9), containing 9{,}634 four-level human-annotated pairs (grades~3/2/1/0: 5{,}313 / 3{,}235 / 112 / 974) and 244{,}966 unjudged candidates. We report nDCG@$K$, Recall@$K$, and tr.\,BA across the lower ($G_2$ vs.~$G_0$) and upper ($G_3$ vs.~$G_2$) boundaries against both judged and unjudged negatives to reflect deployed search distributions.

\paragraph{TREC DL 19/20.}
The TREC Deep Learning (DL) tracks~\citep{trec19,trec20} serve as standard benchmarks for text passage reranking, built upon the MS MARCO dataset with fine-grained human relevance judgments. Following the ERank protocol, candidate pools consist of the top-100 passages per topic retrieved via BM25 from Pyserini's prebuilt \texttt{msmarco-v1-passage} index. Evaluations use official four-level graded qrels across judged topics (43 for DL19, 54 for DL20). We report nDCG@10 (annual and averaged) and tr.\,BA across the decision boundary ($G_2$ vs.~$G_0$), where the lower boundary is assessed against both judged negatives and the pooled judged/unjudged set.

\paragraph{MMDocIR.}
MMDocIR~\citep{mmdocir} benchmarks page-level retrieval from visually
rich PDFs across 10 domains. Following ZipRerank, we rerank the top-20
pages retrieved within each query's source document by $\mathrm{DSE}_{\textit{wiki-ss}}$ or
ColQwen2. Although training uses four-level annotator grades
(Appendix~\ref{app:crossmodal_data}), evaluation follows the official
binary labels: pages in the ground-truth set are positive, and all
remaining candidate pages are treated as implicit negatives, with no
separate unjudged category.
We report official Recall@$K$ for $K \in \{1,3,5\}$ and tr.\,BA
on this single relevant-versus-irrelevant boundary.
Because positive labels require evidence supporting the answer,
this boundary differs from the Grade-2-versus-Grade-0 comparison on
MultiVENT; their BA values therefore measure different operational
distinctions.

All three benchmarks share an identical scoring rule and threshold-transfer protocol, while spanning diverse modalities, candidate retrieval strategies, and label granularities (Table~\ref{tab:benchmarks}). Rather than enforcing artificial metric uniformity across mismatched label spaces, we evaluate each benchmark using its community-standard ranking metric---nDCG and Recall via \texttt{pytrec\_eval} (exponential gain $2^{\mathrm{rel}}{-}1$) for MultiVENT and TREC~DL, and the official page-level evaluator for MMDocIR---supplemented by the shared tr.\,BA task.

\newcolumntype{C}[1]{>{\centering\arraybackslash}p{#1}}
\newcolumntype{Y}{>{\centering\arraybackslash}X}

\begin{table}[t]
\centering
\footnotesize
\setlength{\tabcolsep}{3pt}
\renewcommand{\arraystretch}{1.0}
\caption{Benchmark evaluation profiles and protocols. Scoring rule, two-stage training pipeline, and threshold-transfer protocol are identical across benchmarks. $G_k$ denotes relevance grade $k$.}
\label{tab:benchmarks}
\begin{tabularx}{\linewidth}{>{\raggedright\arraybackslash}p{0.26\linewidth} Y Y Y}
\toprule
\textbf{Dimension} & \textbf{MultiVENT 2.0} & \textbf{TREC DL 19/20} & \textbf{MMDocIR} \\
\midrule
\multicolumn{4}{l}{\textit{\textbf{Benchmark Profile}}} \\
Modality & Video frames & Text passages & Page images \\
Domain / Task & Video retrieval & Passage rerank & Doc/page retrieval \\
Queries / Topics & 2{,}546 & 43 / 54 & 1{,}658 \\
Relevance labels & 4-level ($G_0$--$G_3$) & 4-level ($G_0$--$G_3$) & Binary  (rel./irrel.) \\
First-stage retriever & OmniEmbed & BM25 & DSE / ColQwen2 \\
Candidate pool & Top-100 / query & Top-100 / topic & Top-20 (in-doc) \\
\midrule
\multicolumn{4}{l}{\textit{\textbf{Evaluation Protocol}}} \\
Ranking metrics & nDCG@$K$, Recall@$K$ & nDCG@10 & Recall@\{1,3,5\} \\
BA boundaries & $G_2$ vs $G_0$\,;\; $G_3$ vs $G_2$ & $G_2$ vs $G_0$\, & Rel. vs Irrel. \\
BA negative pool & Judged / Unjudged & Judged / Unjudged & In-doc non-target \\
\bottomrule
\end{tabularx}
\end{table}

\section{Additional Experiments and Diagnostics}
\label{app:additional_results}

\subsection{Hyperparameter Sensitivity}
\label{app:hyper-sensitivity}

Throughout the main text, we fix $\lambda_{\text{Anchor}} = 1$ and $\beta = 1$ without tuning. Here, we evaluate their sensitivity (Table~\ref{tab:hyper-sensitivity}) across varying configurations while keeping the rest of the setup identical to Sec.~\ref{sec:setup} (including $\lambda_{\text{ListMLE}} = 1$, band boundaries $(0.4, 0.6, 0.8)$, and the evaluation protocol over 20 splits).

\begin{table*}[htbp]
\centering
\small
\setlength{\tabcolsep}{4pt}
\caption{Hyperparameter sensitivity. Default settings are shaded.
Best values within each subtable are bold, including ties at the reported precision.}
\begin{subtable}[t]{0.49\textwidth}
\centering
\caption{Anchor weight $\lambda_{\text{Anchor}}$.}
\label{tab:lambda-anchor}
\begin{tabular}{l cc c c}
\toprule
& \multicolumn{2}{c}{\textbf{Lower (tr.\,BA)}}
& \textbf{Upper}
& \textbf{Ranking} \\
\cmidrule(lr){2-3}
\cmidrule(lr){4-4}
\cmidrule(lr){5-5}
$\lambda_{\text{Anchor}}$
& Judged & Unjudg. & G3/G2 & nDCG@5 \\
\midrule
0.25 & \textbf{70.6} & 85.3 & 66.2 & 65.0 \\
0.5  & 70.5 & 85.4 & 66.6 & \textbf{65.3} \\
0.75 & 70.3 & 85.3 & 66.7 & \textbf{65.3} \\
\rowcolor{gray!12}
1.0  & 70.4 & \textbf{85.6} & 66.8 & \textbf{65.3} \\
2.0  & 70.1 & 85.2 & \textbf{67.3} & 65.1 \\
4.0  & 68.3 & 82.6 & 66.7 & 63.0 \\
\bottomrule
\end{tabular}
\end{subtable}
\hfill
\begin{subtable}[t]{0.49\textwidth}
\centering
\caption{Barrier steepness $\beta$.}
\label{tab:anchor-beta}
\begin{tabular}{l cc c c}
\toprule
& \multicolumn{2}{c}{\textbf{Lower (tr.\,BA)}}
& \textbf{Upper}
& \textbf{Ranking} \\
\cmidrule(lr){2-3}
\cmidrule(lr){4-4}
\cmidrule(lr){5-5}
$\beta$
& Judged & Unjudg. & G3/G2 & nDCG@5 \\
\midrule
0.5 & \textbf{70.9} & 85.1 & 66.5 & \textbf{65.5} \\
\rowcolor{gray!12}
1.0 & 70.4 & \textbf{85.6} & 66.8 & 65.3 \\
2.0 & 70.2 & \textbf{85.6} & \textbf{67.1} & 65.1 \\
$\infty$ & 70.5 & 85.5 & 66.2 & 64.4 \\
\bottomrule
\end{tabular}
\end{subtable}
\label{tab:hyper-sensitivity}
\end{table*}

\paragraph{Sensitivity to anchor weight $\lambda_{\text{Anchor}}$.}
Table~\ref{tab:lambda-anchor} shows limited sensitivity across
the tested settings in the eightfold range $\lambda_{\text{Anchor}} \in [0.25, 2.0]$. Judged tr.\,BA, unjudged tr.\,BA, and nDCG@5 vary by at most $0.5$, $0.4$, and $0.3$ points, respectively, while
upper G3/G2 performance varies by $1.1$ points. Every tested setting in this range outperforms the pointwise BCE baseline on both negative-class comparisons in all 20 splits ($\Delta\text{judged} \in [+1.8, +2.3]$;
$\Delta\text{unjudged} \in [+5.7, +6.1]$).

At $\lambda_{\text{Anchor}} = 4.0$, performance declines: nDCG@5 decreases from $65.3$ under the default configuration to $63.0$, and judged tr.\,BA is close to the BCE baseline ($\Delta\text{judged} = +0.1$ points, with wins in $12/20$ splits). This degradation is consistent with excessive emphasis on band anchoring at the expense of within-band ranking. Although $\lambda_{\text{Anchor}} = 0.25$ yields slightly
higher judged tr.\,BA than the default ($70.6$ vs.\ $70.4$), the default achieves the highest unjudged tr.\,BA and ties for the highest nDCG@5 at the reported precision. These results support the use of the fixed default $\lambda_{\text{Anchor}} = 1$ without task-specific tuning.

\paragraph{Sensitivity to barrier steepness $\beta$.}
The anchor barrier $\mathrm{softplus}(\beta x)/\beta$ has an asymptotic out-of-band slope of one, while $\beta$ controls the sharpness of the transition. Across $\beta \in \{0.5, 1, 2\}$, judged tr.\,BA, unjudged tr.\,BA, upper G3/G2 performance, and nDCG@5 vary by at most $0.7$, $0.5$, $0.6$, and $0.4$ points, respectively (Table~\ref{tab:anchor-beta}).

No tested setting consistently dominates across all four metrics: $\beta = 0.5$ gives the highest judged tr.\,BA and nDCG@5, whereas $\beta = 2$ gives the highest upper G3/G2 performance. The default $\beta = 1$ ties for the highest unjudged tr.\,BA at the reported precision and remains competitive on the other metrics. At the flat $\beta{\to}\infty$ hinge limit (Eq.~\ref{eq:hinge-band}), lower-boundary transfer holds ($70.5$/$85.5$ tr.\,BA) with zero interior gradient, while $\beta{=}1$ smoothing lifts nDCG@5 from $64.4$ to $65.3$ (Appendix~\ref{app:mechanism_controls}).

\subsection{Score Distributions and Tier Geometry}
\label{app:tier_geometry}

\begin{wraptable}{r}{0.48\textwidth}
\centering
\small
\vspace{-10pt}
\caption{Tier separation for the ablation arms in
Table~\ref{tab:ablation}, using judged test candidates.
Ratio denotes $d_{\mathrm{2v0}}/d_{\mathrm{3v2}}$.}
\label{tab:tier_geometry}
\setlength{\tabcolsep}{4pt}
\begin{tabular}{l ccc}
\toprule
\textbf{Method} & $d_{\mathrm{2v0}}$ & $d_{\mathrm{3v2}}$ & \textbf{Ratio} \\
\midrule
BCE               & 0.66 & 0.88 & 0.75 \\
ListMLE-only      & 0.74 & 0.82 & 0.91 \\
Band anchor only  & 1.01 & 0.82 & 1.24 \\
Point anchor only & 1.00 & 0.77 & 1.29 \\
ListMLE + point   & 0.96 & 0.77 & 1.25 \\
\rowcolor{gray!12}
BandRank          & 1.08 & 0.76 & 1.42 \\
\bottomrule
\end{tabular}
\vspace{-10pt}
\end{wraptable}
\paragraph{Tier separation.}
We characterize score separation at the two evaluated boundaries using
Cohen's $d$ on judged MultiVENT~2.0 test candidates at reranking depth 100:
$d_{\mathrm{2v0}} = \frac{\mu_2-\mu_0}{\sqrt{(\sigma_2^2+\sigma_0^2)/2}}$,
\qquad
$d_{\mathrm{3v2}} = \frac{\mu_3-\mu_2}{\sqrt{(\sigma_3^2+\sigma_2^2)/2}}$,
where $\mu_g$ and $\sigma_g$ are the mean and standard deviation of
sigmoid scores for grade $g$.

Compared with BCE, BandRank exhibits greater lower-tier separation ($d_{\mathrm{2v0}}$: $0.66 \to 1.08$) but smaller upper-tier separation
($d_{\mathrm{3v2}}$: $0.88 \to 0.76$), increasing their ratio from $0.75$ to $1.42$ (Table~\ref{tab:tier_geometry}). This pattern is consistent with the target-band layout: the Grade-1 interval $[0.4,0.6]$ separates the bands for Grades~0 and~2, whereas the Grade-2 and Grade-3 bands meet at $0.8$.

However, this geometry alone does not guarantee threshold transfer. Point anchor only has a higher separation ratio than band anchor only ($1.29$ vs.\ $1.24$), yet lower unjudged tr.\,BA ($83.1\%$ vs.\ $84.0\%$). We therefore treat these statistics as descriptive diagnostics, not as sufficient conditions for successful threshold transfer (Sec.~\ref{sec:ablation}).

\begin{wrapfigure}{r}{0.50\textwidth}
    \centering
    \vspace{-12pt}
    \includegraphics[width=\linewidth, height=3.95cm,keepaspectratio]{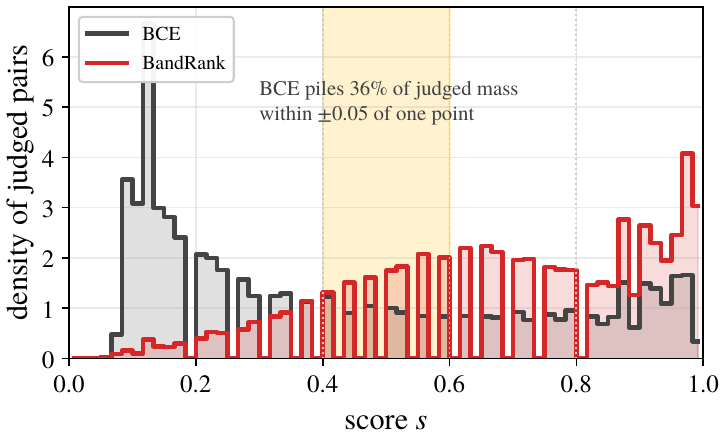}
    \caption{Score densities on MultiVENT~2.0 test candidates (depth 100). Shading: Grade-1 band $[0.4,0.6]$; dotted lines: boundaries $(0.4, 0.6, 0.8)$.}
    \label{fig:score_density}
    \vspace{-15pt}
\end{wrapfigure}

\paragraph{Score-density analysis.}
Figure~\ref{fig:score_density} complements the separation statistics
with score-density plots. For BCE, $36\%$ of judged scores lie within $0.13 \pm 0.05$, and the Grade-0 and Grade-2 medians are only $0.08$ apart ($0.12$ vs.\ $0.20$). For BandRank, the medians are $0.27$ apart
($0.38$ vs.\ $0.65$), straddling the Grade-1 interval. Within-grade variation remains substantial: the Grade-0 standard deviation is $0.22$, compared with BCE's $0.15$. These distributional differences are consistent with Figure~\ref{fig:op}a (Sec.~\ref{sec:ablation}): BA remains near its maximum across the Grade-1 band. On the fixed sigmoid-score scale, this indicates reduced sensitivity to threshold choice on the evaluated candidates.

\subsection{Extended Threshold-Transfer Results}
\label{app:threshold_details}

We provide additional results supporting the boundary-specific comparison in Sec.~\ref{sec:dissociation} and the operating-point analyses in Sec.~\ref{sec:ablation}, following the protocol in Appendix~\ref{app:evaluation_protocol}.

\paragraph{Grade~3 versus the unjudged pool.}
Table~\ref{tab:coarse_boundary} evaluates human Grade-3 candidates against unjudged candidates treated as negatives on MultiVENT~2.0, using the same query-splitting protocol and 20 seeds as Table~\ref{tab:main}. Here, pooled-oracle BA serves as a test-optimized, non-deployable upper bound reference. 
BandRank achieves the highest tr.\,BA ($90.1\%$), exceeding Pointwise BCE ($88.3\%$) and both external rerankers ($86.6\%$--$87.8\%$). Thus, BandRank's shortfall relative to Pointwise BCE on Grade~3 versus Grade~2 does not extend to this coarser comparison.
Moreover, both the ListMLE-only and band-anchor-only variants also outperform the baselines, demonstrating that the advantage on this boundary does not arise exclusively from combining the two objectives.

\begin{table}[htbp]
\centering
\small
\setlength{\tabcolsep}{8pt}
\caption{Performance on Grade~3 versus unjudged candidates on MultiVENT~2.0. Best results per column are in bold.}
\label{tab:coarse_boundary}
\begin{tabular}{l cc}
\toprule
\textbf{Model} & \textbf{tr.\,BA (\%)} & \textbf{Pooled-oracle BA (\%)} \\
\midrule
RankVideo-8B         & 86.6 & 86.8 \\
Qwen3-VL-Reranker-8B & 87.8 & 87.9 \\
Pointwise BCE        & 88.3 & 88.5 \\
\midrule
ListMLE-only         & 89.2 & 89.4 \\
Band anchor only     & 89.7 & 90.0 \\
\rowcolor{gray!12}
\textbf{BandRank}    & \textbf{90.1} & \textbf{90.4} \\
\bottomrule
\end{tabular}
\end{table}

\paragraph{Limited-data calibration.}
\begin{wraptable}{r}{0.48\textwidth}
\centering
\vspace{-10pt}
\small
\setlength{\tabcolsep}{4pt}
\caption{tr.\,BA (\%) on Grade~2 vs. Grade~0 with limited dev queries (20 seeds). Best in bold.}
\label{tab:scarce_dev}
\begin{tabular}{l cc}
\toprule
& \multicolumn{2}{c}{\textbf{Lower (tr.\,BA)}} \\
\cmidrule(lr){2-3}
\textbf{Model} & $30\%$ dev & $n_{\mathrm{dev}}=10$ \\
\midrule
Pointwise BCE    & 68.3 & 66.5 \\
ListMLE-only     & 69.9 & 68.4 \\
Band anchor only & 69.3 & 67.0 \\
\midrule
\rowcolor{gray!12}
\textbf{BandRank} & \textbf{70.4} & \textbf{69.2} \\
\bottomrule
\end{tabular}
\vspace{-10pt}
\end{wraptable}
Table~\ref{tab:scarce_dev} complements Figure~\ref{fig:op}b
by evaluating human Grade-2 versus judged Grade-0 candidates under a fixed budget of ten dev queries against the standard $30\%$ dev split. With ten queries, BandRank achieves $69.2\%$ tr.\,BA, exceeding Pointwise BCE both at the same budget ($66.5\%$) and with the full dev split ($68.3\%$). BandRank also shows the smallest observed decrease across the two settings among the evaluated variants; the band-anchor-only variant does not share this pattern. These results support the limited-data performance of the joint objective, rather than a calibration-efficiency benefit attributable to anchoring alone. Under the zero-calibration setting, the predefined threshold $\tau=0.5$ yields $70.8\%$ BA. As specified in Appendix~\ref{app:evaluation_protocol}, the queries remaining after dev selection are used for testing, so the test sets vary with the calibration budget.

\subsection{Scope of the Threshold-Transfer Claim}
\label{app:transfer_scope}

We test how far the frozen-threshold result of Sec.~\ref{sec:setup} extends. All analyses reuse the existing depth-100 predictions without retraining.

\paragraph{Where the threshold lands.}
Table~\ref{tab:tau_star} lists the threshold $\tau^*$ selected on dev queries. BandRank's thresholds fall where its band layout predicts: $0.516$ on the lower boundary, next to the Grade-1 midpoint $0.5$, and $0.785$ on the upper boundary, next to the Grade-2/Grade-3 boundary $0.8$. Models without an anchor select $0.09$--$0.16$ on the lower boundary, a value that can only be found with labeled data; combined with ListMLE, the point anchor drifts to $0.429$. This is why the untuned default $\tau=0.5$ already reaches $70.8\%$ BA for BandRank (Sec.~\ref{sec:ablation}). The anchor fixes \emph{where} the threshold lies, not how much it varies. Across splits, all fine-tuned models already have small variation. Measured relative to the Grade-2/Grade-0 score gap, BandRank's variation is slightly larger than that of BCE and ListMLE-only. RankVideo-8B is unstable ($\tau^*$ ranges over $[0.00, 0.85]$) because its scores saturate.

\begin{table}[htbp]
\centering
\small
\setlength{\tabcolsep}{6pt}
\caption{Threshold $\tau^*$ selected on dev queries (mean $\pm$ std over 20 random splits) on MultiVENT~2.0, on the $[0,1]$ score scale. The last row gives the location implied by BandRank's band layout $(0.4, 0.6, 0.8)$.}
\label{tab:tau_star}
\begin{tabular}{l ccc}
\toprule
\textbf{Model} & \textbf{G2 vs.\ judged G0} & \textbf{G2 vs.\ unjudged} & \textbf{G3 vs.\ G2} \\
\midrule
Qwen3-VL-Reranker-8B & $0.125 \pm 0.018$ & $0.069 \pm 0.005$ & $0.256 \pm 0.113$ \\
RankVideo-8B         & $0.157 \pm 0.289$ & $0.000 \pm 0.000$ & $0.999 \pm 0.001$ \\
Pointwise BCE        & $0.137 \pm 0.010$ & $0.127 \pm 0.007$ & $0.351 \pm 0.039$ \\
ListMLE-only         & $0.086 \pm 0.011$ & $0.048 \pm 0.004$ & $0.375 \pm 0.056$ \\
Band anchor only     & $0.531 \pm 0.031$ & $0.426 \pm 0.018$ & $0.741 \pm 0.031$ \\
ListMLE + point      & $0.429 \pm 0.043$ & $0.309 \pm 0.023$ & $0.750 \pm 0.059$ \\
\rowcolor{gray!12}
\textbf{BandRank}    & $0.516 \pm 0.025$ & $0.379 \pm 0.017$ & $0.785 \pm 0.033$ \\
\midrule
\textit{Designed location} & \textit{0.5} & -- & \textit{0.8} \\
\bottomrule
\end{tabular}
\end{table}

\paragraph{Shift in language and event type.}
Random splits mix all languages and topics in both dev and test. Table~\ref{tab:group_holdout} instead tunes the threshold on the queries of a \emph{single} group and applies it unchanged to all other groups, using two partitions provided by MultiVENT~2.0: video language (6 groups) and event type (8 groups). Among the fine-tuned models, BandRank has the best average in all four settings and the best worst case in two. Qwen3-VL-Reranker-8B remains stronger on judged negatives, as in Table~\ref{tab:main}. BandRank's averages under language shift ($70.7$ judged, $84.8$ unjudged) stay within $0.8$ points of its random-split values, so its threshold does not depend on dev and test queries sharing a language or topic.

\begin{table}[htbp]
\centering
\small
\setlength{\tabcolsep}{4.2pt}
\caption{tr.\,BA (\%) when the threshold is tuned on one group of queries only and applied unchanged to all other groups (MultiVENT~2.0). Avg./Worst: average and lowest result over the choice of tuning group. Best per column in \textbf{bold}.}
\label{tab:group_holdout}
\begin{tabular}{l cc cc cc cc}
\toprule
& \multicolumn{4}{c}{\textbf{Tuned on one language} (6 groups)} & \multicolumn{4}{c}{\textbf{Tuned on one event type} (8 groups)} \\
\cmidrule(lr){2-5} \cmidrule(lr){6-9}
& \multicolumn{2}{c}{Judged neg.} & \multicolumn{2}{c}{Unjudged neg.} & \multicolumn{2}{c}{Judged neg.} & \multicolumn{2}{c}{Unjudged neg.} \\
\cmidrule(lr){2-3} \cmidrule(lr){4-5} \cmidrule(lr){6-7} \cmidrule(lr){8-9}
\textbf{Model} & Avg. & Worst & Avg. & Worst & Avg. & Worst & Avg. & Worst \\
\midrule
Qwen3-VL-Reranker-8B & \textbf{75.3} & \textbf{71.1} & 81.5 & 79.4 & \textbf{75.3} & \textbf{71.1} & 82.4 & 81.7 \\
RankVideo-8B         & 63.4 & 61.2 & 77.0 & 75.9 & 63.1 & 60.3 & 75.9 & 72.8 \\
Pointwise BCE        & 68.2 & 66.6 & 79.3 & 77.7 & 67.7 & 65.0 & 78.8 & 76.0 \\
ListMLE-only         & 69.4 & 67.5 & 84.3 & \textbf{83.8} & 68.9 & 65.3 & 84.2 & 82.6 \\
Band anchor only     & 68.8 & 67.5 & 83.5 & 81.7 & 68.8 & 66.0 & 83.5 & 81.4 \\
ListMLE + point      & 69.2 & 68.4 & 83.1 & 82.1 & 68.9 & 66.9 & 83.0 & 81.7 \\
\rowcolor{gray!12}
\textbf{BandRank}    & 70.7 & 69.8 & \textbf{84.8} & 83.0 & 69.7 & 66.7 & \textbf{85.2} & \textbf{83.6} \\
\bottomrule
\end{tabular}
\end{table}

\paragraph{Candidate-pool depth.}
Reranking fewer candidates changes the ratio of positives to negatives and removes the easiest negatives. Table~\ref{tab:depth_sweep} repeats the protocol using only the top $20$, $50$, or $100$ candidates per query. At every depth, BandRank is the best fine-tuned model on judged negatives and the best model overall on unjudged negatives. Its tr.\,BA decreases as the pool shrinks ($70.4 \to 69.5$ judged, $85.6 \to 80.6$ unjudged), while its judged threshold stays inside the Grade-1 band ($0.502$--$0.525$). BCE and ListMLE-only keep their thresholds near $0.13$ and $0.05$--$0.10$.

\begin{table}[htbp]
\centering
\small
\setlength{\tabcolsep}{5.0pt}
\caption{tr.\,BA (\%) on MultiVENT~2.0 when only the top-$d$ candidates of each query are reranked and evaluated. Best per column in \textbf{bold}.}
\label{tab:depth_sweep}
\begin{tabular}{l ccc ccc}
\toprule
& \multicolumn{3}{c}{\textbf{G2 vs.\ judged G0}} & \multicolumn{3}{c}{\textbf{G2 vs.\ unjudged}} \\
\cmidrule(lr){2-4} \cmidrule(lr){5-7}
\textbf{Model} & $d{=}20$ & $d{=}50$ & $d{=}100$ & $d{=}20$ & $d{=}50$ & $d{=}100$ \\
\midrule
Qwen3-VL-Reranker-8B & \textbf{74.1} & \textbf{75.1} & \textbf{76.1} & 78.8 & 81.4 & 82.9 \\
RankVideo-8B         & 63.3 & 63.3 & 63.3 & 72.4 & 74.9 & 77.0 \\
Pointwise BCE        & 67.8 & 68.2 & 68.3 & 76.0 & 77.9 & 79.5 \\
ListMLE-only         & 69.0 & 69.5 & 69.9 & 79.6 & 82.4 & 84.4 \\
Band anchor only     & 68.8 & 69.0 & 69.3 & 79.3 & 81.8 & 84.0 \\
ListMLE + point      & 68.7 & 68.8 & 68.9 & 78.5 & 81.4 & 83.3 \\
\rowcolor{gray!12}
\textbf{BandRank}    & 69.5 & 69.9 & 70.4 & \textbf{80.6} & \textbf{83.6} & \textbf{85.6} \\
\bottomrule
\end{tabular}
\end{table}

\subsection{Anchor Mechanism Controls: Curvature vs.\ Flatness}
\label{app:mechanism_controls}

Sec.~\ref{sec:ablation} showed that while standalone 4-level Point and Band anchors both establish a usable global scale ($69.7$/$81.4$ and $69.9$/$83.3$ untuned BA@0.5 on judged/unjudged negatives, vs.\ $57.4$/$59.4$ for binary BCE), combining them with ListMLE degrades Soft-BCE ($63.2$ nDCG@5, $\tau^* = 0.429$) yet improves BandRank ($65.3$ nDCG@5, $\tau^* = 0.516$). Here we test whether this gap arises from BandRank's interval width or from its stronger restoring force: as derived in Appendix~\ref{app:gradient_analysis}, Soft-BCE has roughly half the restoring curvature (second derivative) of BandRank near the $G_1$ and $G_2$ midpoints ($0.250, 0.206$ vs.\ $0.480, 0.471$), leaving it too weak to counter ListMLE's downward pull on $G_2$.

\begin{table}[htbp]
\centering
\footnotesize
\setlength{\tabcolsep}{3.2pt}
\caption{Mechanism controls isolating restoring curvature at $m_g$ and interior flatness ($\beta{\to}\infty$ hinge limit) when paired with ListMLE on MultiVENT~2.0 ($\tau^*$: dev-tuned threshold, ideally near $0.5$). Best per column in \textbf{bold}.}
\label{tab:mechanism_controls}

\begin{tabular}{@{}l cc cc c c@{}}
\toprule
& \multicolumn{2}{c}{\textbf{nDCG}} & \multicolumn{2}{c}{\textbf{Lower tr.\,BA}} & & \textbf{BA@0.5} \\
\cmidrule(lr){2-3} \cmidrule(lr){4-5}
\textbf{Anchor Coupled with ListMLE} & \textbf{@1} & \textbf{@5} & \textbf{Judg.} & \textbf{Unjudg.} & $\boldsymbol{\tau^*}$ & \textbf{(J / U)} \\
\midrule
Unscaled Soft-BCE point    & 64.4 & 63.2 & 68.9 & 83.3 & 0.429 & 68.9 / 77.6 \\
Curvature-matched BCE point ($1.92\times$/$2.29\times$) & 66.4 & 65.2 & 70.2 & 85.3 & 0.520 & 70.5 / 83.5 \\
Curvature-matched softplus point ($\kappa_1{=}0.96,\kappa_2{=}0.94$) & \textbf{66.7} & 65.2 & \textbf{71.2} & 85.5 & 0.483 & \textbf{70.9} / 83.1 \\
Zero-penalty hinge band ($\beta{\to}\infty$, Eq.~\ref{eq:hinge-band}) & 65.2 & 64.4 & 70.5 & 85.5 & 0.526 & 70.1 / \textbf{85.2} \\
\rowcolor{gray!12}
\textbf{BandRank ($\beta{=}1$, Ours)}                & 66.4 & \textbf{65.3} & 70.4 & \textbf{85.6} & 0.516 & 70.8 / 83.2 \\
\bottomrule
\end{tabular}
\end{table}

Table~\ref{tab:mechanism_controls} evaluates both factors directly. First, we match BandRank's midpoint curvature in two ways: (a) multiplying Soft-BCE on $G_1, G_2$ by $1.92{\times}$ and $2.29{\times}$, or (b) shrinking our softplus band to a single point ($\ell_g = u_g = m_g$, scaled by $\kappa_g = a''_g(m_g)/(0.5\beta)$). Both controls eliminate the threshold drift ($\tau^* = 0.520$ and $0.483$) and match BandRank ($65.2$ vs.\ $65.3$ nDCG@5; for the softplus point, paired $95\%$ CIs of the difference from BandRank all span zero: $[-0.28, +0.21]$ nDCG@5, $[-0.90, +2.48]$ judged tr.\,BA, and $[-0.91, +0.50]$ unjudged tr.\,BA). Second, taking $\beta \to \infty$ produces a flat hinge band with strictly zero penalty inside $[\ell_g, u_g]$ (Eq.~\ref{eq:hinge-band}); it preserves threshold transfer ($70.5$/$85.5$ tr.\,BA and $85.2$ unjudged BA@0.5), while smooth $\beta = 1$ edges improve ranking ($65.3$ vs.\ $64.4$ nDCG@5; diff $+0.84$, $95\%$ CI $[+0.54, +1.18]$). Overall, Soft-BCE lags due to weak restoring force rather than zero width, and BandRank ($\beta = 1$) supplies sufficient bounded restoring force naturally without per-grade reweighting.

\subsection{Per-Query Score Alignment and Shared-Threshold Gap}
\label{app:mismatch_diagnostics}

\paragraph{Shared threshold vs.\ per-query oracle.}
A higher tr.\,BA could come either from stronger separation within each query or from better score alignment across queries. To separate the two effects, Table~\ref{tab:global_regret} compares tr.\,BA (one frozen threshold $\tau^*$ shared across all test queries) against a \textbf{Per-query Oracle BA} that picks a separate optimal cutoff $\tau_q^*$ for each test query containing both classes. Their difference, $\Delta = \text{Oracle BA - tr.BA}$ (\emph{global-threshold regret}), measures the accuracy lost by using one shared threshold instead of per-query cutoffs. Compared with ListMLE-only, BandRank leaves Per-query Oracle BA essentially unchanged ($+0.1$ to $+0.4$ points) while consistently shrinking the shared-threshold loss $\Delta$ ($-0.4$/$-1.1$ on MultiVENT Judged/Unjudged, $-1.3$ on TREC~DL judged $G_0$, and $-3.5$/$-2.5$ on MMDocIR), showing that the transfer gain comes from reducing cross-query score-location mismatch.

\begin{table}[!htbp]
\centering
\footnotesize
\setlength{\tabcolsep}{6.0pt}
\caption{Separating within-query class separation (Per-query Oracle BA, $\uparrow$) from the accuracy lost under a single shared threshold (global-threshold regret $\Delta = \text{Oracle BA} - \mathrm{tr.\,BA}$, $\downarrow$). Best in \textbf{bold}.}
\label{tab:global_regret}
\begin{tabular}{l l ccc}
\toprule
\textbf{Benchmark} & \textbf{Model} & \textbf{tr.\,BA} ($\uparrow$) & \textbf{Oracle BA} ($\uparrow$) & $\boldsymbol{\Delta}$ ($\downarrow$) \\
\midrule
\multirow{3}{*}{MultiVENT (Judged)}
  & Pointwise BCE & 68.3 & 87.3 & 19.0 \\
  & ListMLE-only  & 69.9 & 88.3 & 18.4 \\
  & \cellcolor{gray!12}\textbf{BandRank} & \cellcolor{gray!12}\textbf{70.4} & \cellcolor{gray!12}\textbf{88.4} & \cellcolor{gray!12}\textbf{18.0} \\
\midrule
\multirow{3}{*}{MultiVENT (Unjudged)}
  & Pointwise BCE & 79.5 & 89.6 & 10.1 \\
  & ListMLE-only  & 84.4 & 94.7 & 10.3 \\
  & \cellcolor{gray!12}\textbf{BandRank} & \cellcolor{gray!12}\textbf{85.6} & \cellcolor{gray!12}\textbf{94.8} & \cellcolor{gray!12}\textbf{9.2} \\
\midrule
\multirow{3}{*}{TREC~DL (Judged $G_0$)}
  & Pointwise BCE & 78.5 & 88.3 & 9.8 \\
  & ListMLE-only  & 82.1 & 90.8 & 8.7 \\
  & \cellcolor{gray!12}\textbf{BandRank} & \cellcolor{gray!12}\textbf{83.8} & \cellcolor{gray!12}\textbf{91.2} & \cellcolor{gray!12}\textbf{7.4} \\
\midrule
\multirow{2}{*}{MMDocIR (DSE)}
  & ListMLE-only  & 79.0 & 97.0 & 18.0 \\
  & \cellcolor{gray!12}\textbf{BandRank} & \cellcolor{gray!12}\textbf{82.7} & \cellcolor{gray!12}\textbf{97.2} & \cellcolor{gray!12}\textbf{14.5} \\
\midrule
\multirow{2}{*}{MMDocIR (ColQwen2)}
  & ListMLE-only  & 80.5 & 97.0 & 16.5 \\
  & \cellcolor{gray!12}\textbf{BandRank} & \cellcolor{gray!12}\textbf{83.2} & \cellcolor{gray!12}\textbf{97.2} & \cellcolor{gray!12}\textbf{14.0} \\
\bottomrule
\end{tabular}
\end{table}

\paragraph{Per-query score locations.}
Table~\ref{tab:query_centers} inspects where each relevance grade actually lands on individual queries by computing each query's mean score $\mu_{q,g}$ per grade and its own best cutoff $\tau_q^*$ (reporting mean $\pm$ standard deviation, std, across test queries). Under BCE and ListMLE-only, $G_2$ scores drift low ($0.295$ and $0.261$) and per-query optimal cutoffs sit near $0.2$. BandRank places the $G_2$ mean inside its target band ($0.630$) and the $G_3$ mean right next to its lower boundary ($0.784$ vs.\ $0.8$) and centers $\tau_q^*$ at $0.494{\pm}0.152$, right at the target midpoint $0.5$. Dividing the across-query std of $\mu_{q,2}$ by the mean $G_2$--$G_0$ gap (\textbf{$G_2$ std/Gap}) shows that relative cross-query drift drops by $42$--$51\%$ across all three benchmarks ($1.64/1.46 \to 0.85$ on MultiVENT; $0.56 \to 0.28$ on TREC~DL; $0.93 \to 0.45$ on MMDocIR-DSE).

\begin{table}[!htbp]
\centering
\footnotesize
\setlength{\tabcolsep}{2.8pt}
\caption{Per-query grade mean scores $\mu_{q,g}$ and per-query optimal cutoffs $\tau_q^*$ (mean $\pm$ std across MultiVENT~2.0 test queries). Best in \textbf{bold}.}
\label{tab:query_centers}
\resizebox{\linewidth}{!}{%
\begin{tabular}{@{}l ccc cc c@{}}
\toprule
\textbf{Model} & \textbf{$\boldsymbol{G_0}$ center} & \textbf{$\boldsymbol{G_2}$ ($[0.6,0.8]$)} & \textbf{$\boldsymbol{G_3}$ ($[0.8,1]$)} & \textbf{$\boldsymbol{G_2{-}G_0}$ Gap ($\uparrow$)} & \textbf{$\boldsymbol{G_2}$ std/Gap ($\downarrow$)} & \textbf{Per-query $\boldsymbol{\tau_q^*}$} \\
\midrule
Pointwise BCE     & $0.174{\pm}0.147$ & $0.295{\pm}0.199$ & $0.551{\pm}0.286$ & 0.121 & 1.64 & $0.224{\pm}0.153$ \\
ListMLE-only      & $0.117{\pm}0.161$ & $0.261{\pm}0.211$ & $0.488{\pm}0.294$ & 0.144 & 1.46 & $0.185{\pm}0.168$ \\
ListMLE + Point & $0.369{\pm}0.224$ & $0.577{\pm}0.213$ & $0.751{\pm}0.212$ & 0.208 & 1.02 & $0.441{\pm}0.163$ \\
Band anchor only  & $0.436{\pm}0.202$ & $0.619{\pm}0.159$ & $0.768{\pm}0.166$ & 0.183 & 0.87 & $0.502{\pm}0.138$ \\
\rowcolor{gray!12}
\textbf{BandRank} & $0.417{\pm}0.218$ & $0.630{\pm}0.181$ & $0.784{\pm}0.182$ & \textbf{0.213} & \textbf{0.85} & $0.494{\pm}0.152$ \\
\bottomrule
\end{tabular}%
}
\end{table}

\subsection{Human Audit and False-Negative Sensitivity on Unjudged Negatives}
\label{app:unjudged_audit}
Three lab members blindly graded $811$ unique unjudged top-100 test pairs across $120$ random MultiVENT~2.0 queries under the official 4-level rubric ($2$ random plus each model's top-$2$ unjudged items, $240$ pairs/group; pairwise $\ge G_2$ agreement $93.8\text{--}95.8\%$): by majority vote, only $1.2\%$ ($3/240$) of random items and $6.3\%$ ($13\text{--}15/240$) of top-$2$ items for BandRank/BCE/ListMLE-only ($1.2\%$ for Qwen) are relevant ($\ge G_2$), showing no bias favoring BandRank. Across all $245\text{K}$ unjudged pairs (Table~\ref{tab:unjudged_sensitivity}), BandRank leads under both FNR debiasing ($\text{TNR}_{\text{corr}} = (\text{TNR}_{\text{obs}} - \rho(1-\text{TPR}))/(1-\rho)$) and top-$k$ exclusions.

\begin{table}[htbp]
\centering
\footnotesize
\setlength{\tabcolsep}{4.0pt}
\caption{Sensitivity of Unjudged tr.\,BA (\%) across the $245\text{K}$ MultiVENT~2.0 pool under FNR TNR corrections ($\rho \in \{1\%, 5\%, 10\%\}$) and per-query top-$k$ unjudged exclusions. Best in \textbf{bold}.}
\label{tab:unjudged_sensitivity}

\begin{tabular}{l c ccc cc}
\toprule
& \textbf{Standard} & \multicolumn{3}{c}{\textbf{FNR-Corrected tr.\,BA}} & \multicolumn{2}{c}{\textbf{Top-$k$ Excluded tr.\,BA}} \\
\cmidrule(lr){3-5} \cmidrule(lr){6-7}
\textbf{Model} & \textbf{Unjudg.\ tr.\,BA} & $\rho{=}1\%$ & $\rho{=}5\%$ & $\rho{=}10\%$ & Drop top-1 & Drop top-5 \\
\midrule
Pointwise BCE        & 79.5 & 79.8 & 81.0 & 82.8 & 79.9 & 81.6 \\
Qwen3-VL-Reranker-8B & 82.9 & 83.2 & 84.6 & 86.5 & 83.3 & 84.9 \\
ListMLE-only         & 84.4 & 84.7 & 86.2 & 88.2 & 84.7 & 86.1 \\
\rowcolor{gray!12}
\textbf{BandRank}    & \textbf{85.6} & \textbf{85.9} & \textbf{87.4} & \textbf{89.5} & \textbf{86.0} & \textbf{87.4} \\
\bottomrule
\end{tabular}
\end{table}

\subsection{Loss Ablations on TREC DL and MMDocIR}
\label{app:crossmodal_controls}
Repeating the loss ablation of Sec.~\ref{sec:ablation} on TREC~DL~19/20 ($52.7\%$ judged, $2{,}467$ judged $G_0$) and MMDocIR ($100\%$ binary labels) in Table~\ref{tab:crossmodal_controls}, BandRank widens its tr.\,BA lead over ListMLE-only ($+1.7$ and $+3.7$/$+2.7$, $20/20$ splits) and ListMLE + Point ($+1.3$ and $+2.7$/$+2.0$), lifts untuned BA@0.5 by $+10.0$--$+24.2$, and outperforms BCE and the Qwen3 rerankers (smaller margins over BCE on MMDocIR reflect its single binary cut).

\begin{table}[htbp]
\centering
\footnotesize
\caption{Cross-modal loss ablations and untuned BA@0.5 (Qwen3-8B on TREC~DL, Qwen3-VL-8B-Instruct on MMDocIR; on TREC~DL, Judged uses $G_0$ qrels and All uses $G_0{+}$unjudged as in Table~\ref{tab:transferba}). Best per column in \textbf{bold}.}
\label{tab:crossmodal_controls}
\begin{subtable}{\textwidth}
\centering
\setlength{\tabcolsep}{10.5pt}
\caption{Text passage reranking on TREC~DL~19/20 (BM25 top-100).}
\begin{tabular}{l ccc}
\toprule
\textbf{Objective} & \textbf{nDCG@10} & \textbf{Judged tr.\,BA ($G_0$)} & \textbf{BA@0.5 (All)} \\
\midrule
Pointwise BCE     & 68.4 & 78.5 & 67.1 \\
ListMLE-only      & 72.3 & 82.1 & 63.6 \\
ListMLE + Point & 72.4 & 82.5 & 86.7 \\
Qwen3-Reranker-8B & 70.7 & 82.0 & 84.7 \\
\rowcolor{gray!12}
\textbf{BandRank} & \textbf{72.6} & \textbf{83.8} & \textbf{87.8} \\
\bottomrule
\end{tabular}
\end{subtable}

\vspace{4pt}

\begin{subtable}{\textwidth}
\centering
\setlength{\tabcolsep}{5.0pt}
\caption{Visual document reranking on MMDocIR (top-20 pages).}
\begin{tabular}{l cccc cccc}
\toprule
& \multicolumn{4}{c}{\textbf{DSE}$_{\textit{wiki-ss}}$} & \multicolumn{4}{c}{\textbf{ColQwen2}} \\
\cmidrule(lr){2-5} \cmidrule(lr){6-9}
\textbf{Objective} & \textbf{R@3} & \textbf{R@5} & \textbf{tr.\,BA} & \textbf{BA@0.5} & \textbf{R@3} & \textbf{R@5} & \textbf{tr.\,BA} & \textbf{BA@0.5} \\
\midrule
Pointwise BCE        & 84.5 & 88.6 & 80.1 & 78.7 & 83.6 & 87.8 & 82.7 & 78.2 \\
ListMLE-only         & 83.5 & 88.1 & 79.0 & 65.3 & 84.8 & 88.8 & 80.5 & 73.3 \\
ListMLE + Point    & 84.1 & 88.3 & 80.0 & 68.3 & 85.0 & 88.9 & 81.2 & 79.6 \\
Qwen3-VL-Reranker-8B & \textbf{86.1} & \textbf{89.5} & 81.1 & 67.7 & \textbf{86.9} & \textbf{90.4} & 81.4 & 67.8 \\
\rowcolor{gray!12}
\textbf{BandRank}    & 85.5 & 89.2 & \textbf{82.7} & \textbf{82.8} & 86.0 & 89.6 & \textbf{83.2} & \textbf{83.3} \\
\bottomrule
\end{tabular}
\end{subtable}
\end{table}

\section{Supplementary Analysis of Query-Wise Score Normalization}
\label{app:normalization}

We examine whether training-free, query-wise score transformations can substitute for training-time anchoring. A strictly monotone global map (e.g., Platt scaling) only relocates the dev-selected threshold and leaves tr.\,BA unchanged, whereas query-conditioned shifts preserve within-query rankings but alter cross-query comparisons. Using label-free statistics of each query's retrieved pool, we evaluate mean centering ($s-\mu_{\mathrm{pool}}$), standardization ($(s-\mu_{\mathrm{pool}})/\sigma_{\mathrm{pool}}$), pool-max shifting ($s-s^{(\mathrm{pool})}_{\max}$), and a first-stage shift ($s-0.5\,s^{(1)}_{\max}$, where $s^{(1)}_{\max}$ is the query's top first-stage retrieval score). Thresholds are selected on dev and frozen on test as in Sec.~\ref{sec:setup}. The per-query threshold oracle is a test-optimized, macro-averaged diagnostic, not an attainable bound on pooled tr.\,BA.

\begin{table}[htbp]
\centering
\small
\setlength{\tabcolsep}{4.0pt}
\caption{
tr.\,BA (\%) on the MultiVENT~2.0 lower boundary (Grade~2 vs.\ judged Grade~0) under query-wise score normalization. Bold indicates the best non-oracle result for each model. The per-query threshold oracle is an empirical diagnostic reference.
}
\label{tab:norm}
\begin{tabular}{l cccc}
\toprule
\textbf{Transformation}
& \textbf{BCE}
& \textbf{ListMLE-only}
& \textbf{BandRank}
& \textbf{Qwen3-VL-Reranker-8B} \\
\midrule
Raw scores ($s$)
& 68.3 & 69.9 & 70.4 & 76.1 \\

Mean-centered ($s-\mu_{\mathrm{pool}}$)
& 68.9 & \textbf{71.4} & \textbf{73.5} & 75.6 \\

Standardized
($\frac{s-\mu_{\mathrm{pool}}}{\sigma_{\mathrm{pool}}}$)
& 68.3 & 69.9 & 72.2 & 73.4 \\

First-stage shifted ($s-0.5s_{\max}^{(1)}$)
& \textbf{69.2} & 71.2 & 71.4 & \textbf{76.5} \\

Pool-max shifted ($s-s_{\max}^{(\mathrm{pool})}$)
& 54.8 & 55.9 & 67.3 & 71.1 \\
\midrule
\rowcolor{gray!12}
\textit{Per-query threshold oracle}
& \textit{87.3}
& \textit{88.3}
& \textit{88.4}
& \textit{90.4} \\
\bottomrule
\end{tabular}
\end{table}

On MultiVENT~2.0, mean centering is the most effective transformation for the fine-tuned models. It raises BandRank from $70.4$ to $73.5$ and ListMLE-only from $69.9$ to $71.4$, widening the gap between them from $0.5$ to $2.1$ points; normalization thus complements rather than replaces interval anchoring. The benefit is model-dependent: Qwen3-VL-Reranker-8B changes by less than one point under mean centering or the first-stage shift, and pool-max shifting degrades every model.

Query-wise normalization nonetheless has two limitations. First, applying a global $\tau$ after mean centering equals an adaptive threshold $\tau+\mu_{\mathrm{pool}}$, making decisions dependent on the retriever and pool depth. Second, its effect varies across benchmarks: on each primary boundary, mean centering alters BandRank by $+4.7$ ($82.7 \to 87.4$) on MMDocIR (DSE) but $-12.4$ ($83.8 \to 71.4$) on TREC~DL, while pool-max shifting yields $+6.4$ and $-1.6$, respectively.\footnote{TREC~DL uses Grade~2 vs.\ judged Grade~0 here; Table~\ref{tab:transferba} additionally treats unjudged passages as negatives.} Because the per-query positive rate spans $0$--$100\%$ on TREC~DL (vs.\ $0$--$40\%$ on MMDocIR), $\mu_{\mathrm{pool}}$ partly reflects candidate relevance; subtracting it discards signal alongside the offset. Thus, query-wise normalization remains an optional per-benchmark adjustment, whereas our anchored scale needs no pool statistics at inference.

\end{document}